\documentclass[letterpaper]{article} 
\usepackage[algo2e,ruled,vlined]{algorithm2e} 
\usepackage{aaai2027}  
\usepackage[hyphens]{url}  
\usepackage{graphicx} 
\usepackage{natbib}  
\usepackage{caption} 
\usepackage{newfloat}
\usepackage{listings}
\DeclareCaptionStyle{ruled}{labelfont=normalfont,labelsep=colon,strut=off} 
\usepackage{booktabs}

\usepackage{colortbl}
\usepackage{makecell}
\usepackage{multirow}
\usepackage{amsmath}
\usepackage{amssymb}

\usepackage{array} 
\newcommand{\promptbox}[1]{\parbox[c]{5.5cm}{\raggedright #1}} 

\title{CORE-VAD: Context-Aware Video Anomaly Detection Under Label Shift}

\author{
    Juhyun Park\equalcontrib,
    Giyeol Kim\equalcontrib,
    Chanho Eom\corresponding
}

\affiliations{
    Graduate School of Advanced Imaging Science, Multimedia \& Film,\\
    Chung-Ang University, Seoul, Korea\\
    \{juhyunpark, giyeolkim, cheom\}@cau.ac.kr\\
    \url{https://perceptualai-lab.github.io/CORE-VAD/}
}

\begin{document}

\maketitle

\begin{abstract}
Weakly Supervised Video Anomaly Detection (WSVAD) learns snippet-level anomaly detection from video-level labels and has achieved strong performance when the association between an event and its anomaly label remains stable. However, in real-world scenarios, the same event can be normal or abnormal depending on its context, leading to test-time and train-time label shifts that conventional MIL-based methods struggle to handle. We propose CORE-VAD, a context-aware WSVAD framework that leverages a pre-trained multimodal large language model (MLLM) as a discriminative encoder to capture contextual differences of the same event. To reduce computational overhead, CORE-VAD incorporates parameter-free token pruning that removes temporally redundant and anomaly-irrelevant visual tokens. We further introduce Cumulative Deviation and a Context-Aware MIL (CA-MIL) loss to explicitly supervise context-dependent abnormal snippets that can be missed by the standard MIL loss. Extensive experiments on multiple VAD benchmarks demonstrate that CORE-VAD effectively addresses both test-time and train-time label shifts while maintaining computational efficiency.
\end{abstract}
\section{Introduction}
\label{sec:intro}
Video Anomaly Detection (VAD) aims to identify abnormal events in videos and plays a critical role in real-world applications such as public safety~\cite{hashimoto2022unsupervised} and autonomous driving~\cite{yao2022dota}. In such applications, abnormality often depends on the surrounding context, requiring VAD systems to consider contextual information rather than relying solely on the observed event itself.

\begin{figure}[!t]
  \centering
  \includegraphics[width=1.0\columnwidth]{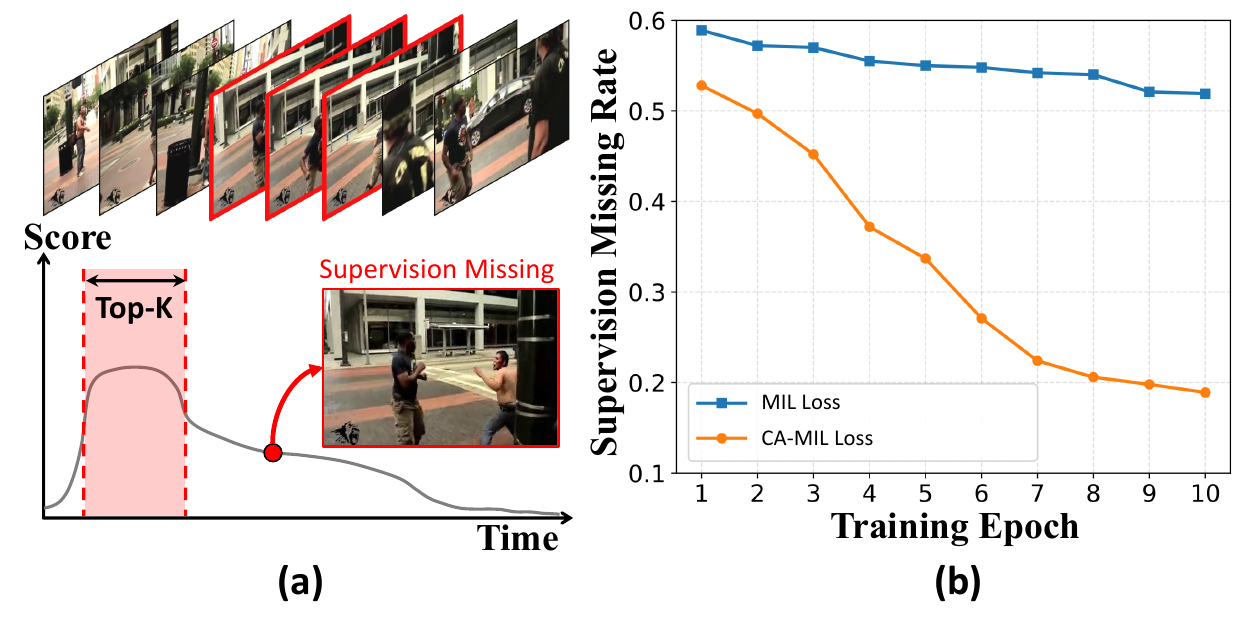}
  \caption{Illustration of why MIL-based WSVAD struggles under label shift. (a) As the same event is supervised toward a low score in normal bags, the abnormal snippet is left without supervision as it does not enter the top-\textit{k} selection of the standard MIL loss. (b) Supervision Missing Rate under label shift on CueBench across training epochs, where the MIL loss remains high while our CA-MIL loss steadily reduces it.}
  \label{fig:teaser}
\end{figure}

Since anomalies are inherently rare and obtaining frame-level annotations is highly labor-intensive, weakly supervised VAD (WSVAD)~\cite{zhou2023dual, joo2023clip, pu2023learning, cho2023look} has been widely studied. WSVAD learns to identify abnormal patterns using only video-level labels indicating whether a video is normal or anomalous. To effectively leverage such coarse supervision, Multiple Instance Learning (MIL) has emerged as the dominant paradigm due to its natural alignment with this setting. Specifically, MIL treats each video as a bag and its temporal snippets as instances. A normal video forms a normal bag, in which all snippets are assumed to be normal, whereas an abnormal video forms an abnormal bag containing at least one anomalous snippet. Since the locations of anomalous snippets are unknown, models typically select the top-$k$ highest-scoring snippets from each positive bag as pseudo-anomalous snippets. These snippets are then used to train the model to assign higher anomaly scores to anomalous patterns than to normal ones.

While MIL can be effective when an event is always assigned the same anomaly label, it may become unreliable when the same event is labeled differently across contexts. In real-world scenarios, an event may be considered normal or anomalous depending on contextual factors such as the location or surrounding situation. For example, fighting may be abnormal in a public space but normal in a boxing gym. We define this phenomenon into two forms of label shift: test-time and train-time label shifts. Test-time label shift occurs when the label of an event changes from training to test time. In contrast, train-time label shift occurs when identical events are labeled as normal or anomalous within the training set depending on their contexts. In both cases, correctly identifying the anomaly label requires leveraging the context in which the event occurs, rather than the event alone.

However, since existing MIL-based methods~\cite{Sultani_2018_CVPR, tian2021weakly, lv2023unbiased} assume that an event has a consistent anomaly label, they cannot effectively handle either form of label shift. Under test-time label shift, the model is trained to classify an event according to the label observed in the training set. Therefore, when the same event appears with the opposite label at test time, the model cannot adapt to this unseen label and may misclassify the event accordingly. Under train-time label shift, the failure arises from how the MIL objective is optimized. Since all snippets in a normal bag are assumed to be normal, the model is trained to assign low anomaly scores to every event within that bag. If the same event also appears in an abnormal bag, it becomes less likely to be selected as one of the top-$k$ snippets, since the model has already learned to assign it a low score from the normal bag. As a result, other unrelated snippets may be selected instead, leaving the true anomalous snippet without supervision. As shown in Fig.~\ref{fig:teaser}~(a), although the frames outlined in red correspond to the true anomalous event, they are excluded from the top-$k$ selection since the model has already learned to regard the same event as normal. Figure~\ref{fig:teaser}~(b) further quantifies this effect using frame-level ground truth, measuring how often the true anomalous snippet fails to be selected as a top-$k$ candidate throughout training. Under the conventional MIL loss, this rate remains persistently high throughout training, showing that the anomalous snippet rarely receives supervision even as training progresses.

These observations highlight the need for a model that can distinguish the same event across different contexts and provide appropriate supervision in each case. To this end, it is important to consider two aspects. First, the learned representations should reflect contextual differences between snippets containing the same event. Otherwise, even a context-aware objective cannot guide the anomaly head to assign them different scores. Second, the training objective should directly supervise context-dependent instances with different anomaly labels. Without such supervision, the bag-level loss may be minimized using other high-scoring snippets, leaving these label differences unresolved.

To address these challenges, we propose CORE-VAD (\textbf{CO}ntext-awa\textbf{RE} \textbf{V}ideo \textbf{A}nomaly \textbf{D}etector), which leverages the contextual reasoning capability of a pre-trained multimodal large language model (MLLM) in two ways. First, our analysis shows that MLLM representations distinguish normal and abnormal snippets of the same event across contexts more clearly than features from commonly used visual backbones~\cite{carreira2017quo, radford2021learning}. Motivated by this, we reinterpret the pre-trained MLLM as a discriminative VAD encoder, providing the anomaly head with representations that encode the contextual differences relevant to anomaly detection. To reduce the resulting computational overhead, we further introduce a parameter-free token pruning strategy that removes temporally redundant and anomaly-irrelevant tokens while preserving contextual information. Second, we observe that even for snippets of the same event, their MLLM representations update in different directions across decoder layers depending on context, providing a discriminative signal for identifying context-dependent abnormal snippets. Building on this observation, we define Cumulative Deviation to quantify this layer-wise directional change and introduce a Context-Aware MIL (CA-MIL) loss that uses it to explicitly supervise such snippets. In this way, CORE-VAD guides the anomaly head to distinguish the same event according to its context rather than relying on the event alone.

Our main contributions are summarized as follows:
\begin{itemize}
    \item We identify train-time and test-time label shifts, where event labels change with context and challenge existing MIL-based WSVAD methods.
    
    \item We propose CORE-VAD, which uses a pre-trained MLLM as a discriminative VAD encoder with parameter-free token pruning.
    
    \item We introduce CA-MIL loss with Cumulative Deviation to explicitly supervise context-dependent abnormal snippets missed by standard MIL.
    
\end{itemize}

\section{Related Work}
\subsection{Weakly supervised Video Anomaly Detection}
Weakly Supervised Video Anomaly Detection (WSVAD) learns an instance-level anomaly detector from video-level labels, typically under the multiple instance learning (MIL) formulation. DeepMIL~\cite{Sultani_2018_CVPR} first formulated WSVAD as a MIL problem, selecting the highest-scoring snippet from each bag and enforcing the abnormal bag snippet to score above the normal bag one. RTFM~\cite{tian2021weakly} extends this selection from anomaly scores to feature magnitudes, selecting the top-\textit{k} snippets by magnitude. MSL~\cite{li2022self} instead selects a consecutive snippet sequence with the highest average anomaly score. UMIL~\cite{lv2023unbiased} additionally incorporates ambiguous snippets by separating them from confident ones and learns an anomaly predictor invariant to context bias. Despite their different selection strategies, these objectives can be minimized by supervising only the top-ranked snippets. As a result, snippets whose anomaly labels depend on context rather than the event alone can remain persistently without supervision. In contrast, our CA-MIL loss selects snippets whose MLLM representations encode their contextual differences and explicitly supervises them.

\subsection{Multimodal Large Language Models for VAD}
Recent advances in MLLMs have motivated their use in Video Anomaly Detection (VAD), leveraging their contextual reasoning capability. Existing methods primarily employ MLLMs in a generative manner, using their textual outputs for anomaly detection. LAVAD~\cite{zanella2024harnessing} uses an MLLM to generate frame-level descriptions, whose temporal semantics are aggregated to estimate anomaly scores. VERA~\cite{ye2025vera} learns a set of guiding questions and prompts a frozen MLLM to generate textual reasoning over them, from which anomaly scores are derived. MLLMs have also been explored for Video Anomaly Understanding (VAU), where existing methods~\cite{zhang2024holmes, zhang2025holmes} combine WSVAD models with MLLMs to generate textual descriptions and explanations for detected anomalies, thereby improving interpretability. Unlike these methods that use MLLMs generatively, we reinterpret a pre-trained MLLM as a discriminative VAD encoder and further leverage its contextual reasoning capability as guidance for MIL training.

\section{Method}
In this section, we first analyze the internal representations of pre-trained MLLMs as discriminative encoders (Sec.~\ref{subsec:mllm_analysis}). Based on this analysis, we present the CORE-VAD (Sec.~\ref{subsec:core_vad}). Finally, we introduce the CA-MIL loss for learning a context-dependent decision boundary under label shift (Sec.~\ref{subsec:camil}).

\subsection{Analyzing MLLMs as Discriminative Encoder}
\label{subsec:mllm_analysis}
Under context-dependent label shift, snippets containing the same event can have different anomaly labels depending on their surrounding context. Accordingly, the VAD encoder should preserve the contextual cues that distinguish these snippets rather than representing them primarily by their shared event. Otherwise, the anomaly head receives similar representations and has limited evidence for assigning different anomaly scores. To address this issue, we examine whether the internal representations of pre-trained MLLMs encode anomaly-relevant contextual differences and can serve as discriminative encoders. Throughout our analysis, we divide each video into 16-frame snippets and feed each snippet into the MLLM together with a generic textual prompt (\textit{e.g.}, \textit{``You are an anomaly detection expert. Does this video contain an anomaly?''}). We extract the last text token representation from each Language Model (LM) decoder layer as the snippet embedding and examine how its discriminative and contextual information update across layers.

\begin{figure}[!t]
  \centering
  \includegraphics[width=1.0\columnwidth]{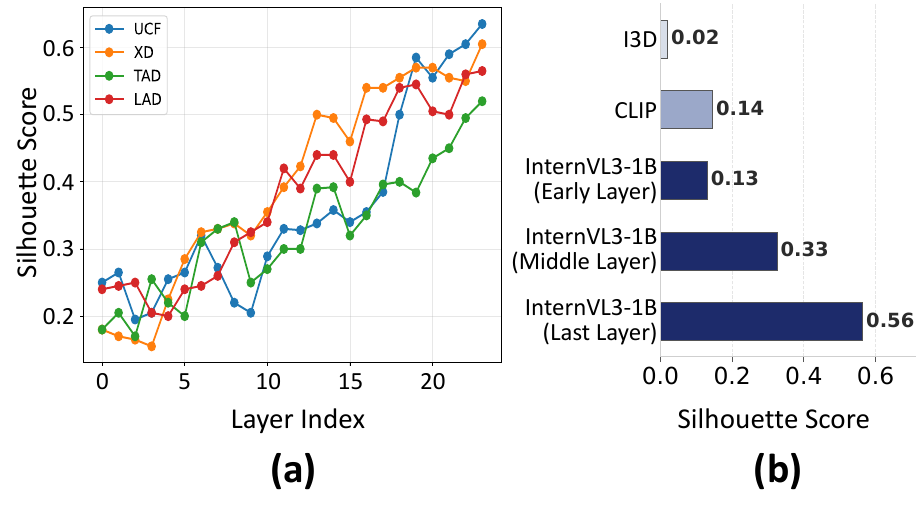}
  \caption{Representation separability of a pre-trained MLLM. (a) Normal-abnormal separability across decoder layers on four VAD benchmarks. (b) Context-dependent separability compared with the visual backbones commonly used in WSVAD.}
  \label{fig:mllm_encoder}
\end{figure}

\paragraph{Layer-wise representation analysis.}
We first analyze whether the internal representations of pre-trained MLLMs encode contextual cues for distinguishing normal and abnormal snippets in VAD. For this analysis, we use InternVL3-1B~\cite{zhu2025internvl3} as a pre-trained MLLM and evaluate its layer-wise representations on four VAD benchmarks~\cite{Sultani_2018_CVPR, wu2020not, wan2021anomaly, lv2021localizing}. We compute the Silhouette score~\cite{rousseeuw1987silhouettes} over the snippet-level embeddings of each decoder layer, treating normal and abnormal snippets as two clusters according to their labels, where a higher score indicates better separation between the two clusters. As shown in Fig.~\ref{fig:mllm_encoder} (a), shallow decoder layers exhibit relatively low Silhouette scores, while deeper layers achieve significantly higher values across all four benchmarks. This trend indicates that the MLLM representations encode increasingly discriminative information through contextual reasoning as they propagate through deeper LM decoder layers.

\paragraph{Backbone comparison under label shift.}
We further examine whether MLLM representations encode contextual differences even when snippets contain the same event. For this analysis, we use the 14 conditional anomaly events (\textit{e.g.}, \textit{crossing road}, \textit{climbing}, and \textit{driving car}) of CueBench~\cite{yu2026cuebench}, where each event can be labeled as normal or abnormal depending on its context. We compare the representations from the early, middle, and last LM decoder layers of InternVL3-1B~\cite{zhu2025internvl3} (Layers 1, 13, and 24) with those from I3D~\cite{carreira2017quo} and CLIP~\cite{radford2021learning}, which are commonly used as visual backbones in WSVAD. For each event, we collect normal and abnormal snippets using frame-level labels and compute the Silhouette score between the two groups, averaged over the 14 events. Since the two groups share the same event and differ in context, a higher score indicates that the representation better captures their contextual difference. As shown in Fig.~\ref{fig:mllm_encoder}(b), I3D and CLIP show low Silhouette scores, indicating that snippets containing the same event are mapped to similar representations regardless of context. In contrast, the MLLM representations show progressively higher separability from the early to the last decoder layer, consistent with the trend in Fig.~\ref{fig:mllm_encoder}(a). This result indicates that contextual differences are encoded more discriminatively as the representations propagate through deeper LM decoder layers. Based on these observations, we reinterpret a pre-trained MLLM as a discriminative VAD encoder.

\begin{figure*}[!t]
	\centering
	\includegraphics[width = 1.0\linewidth]{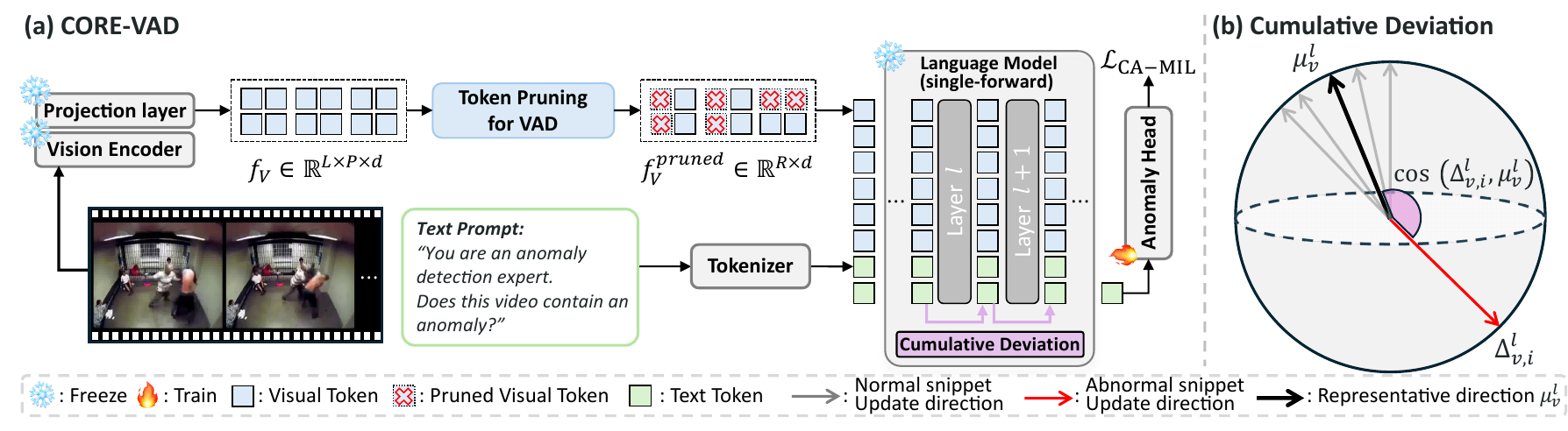}
    \caption{(a) Overview of CORE-VAD, which uses a pre-trained MLLM as a discriminative encoder. (b) Cumulative Deviation measures the layer-wise cosine distance between a snippet update direction and the video-specific representative direction.}
	\label{fig:framework} 
\end{figure*}

\subsection{CORE-VAD}
\label{subsec:core_vad}
\paragraph{MLLM single-forward encoding.}
Based on the analysis in Sec.~\ref{subsec:mllm_analysis}, we introduce CORE-VAD (Fig.~\ref{fig:framework}), which employs the pre-trained MLLM as a frozen encoder for VAD. Given a video, we divide it into $L$-frame snippets and process each snippet with the generic anomaly-related prompt. The frozen vision encoder and projection layer produce visual tokens $f_V \in \mathbb{R}^{L \times P \times d}$, while the prompt is represented as text tokens $f_T \in \mathbb{R}^{M \times d}$, where $P$ and $M$ denote the numbers of visual patch tokens per frame and text tokens, respectively. Before feeding them into the language model, we apply parameter-free token pruning to reduce temporally redundant and anomaly-irrelevant visual tokens. The retained visual tokens $f_V^{\mathrm{pruned}} \in \mathbb{R}^{R \times d}$ are concatenated with the text tokens and processed through a single forward pass of the frozen language model. 
Following the layer-wise analysis in Sec.~\ref{subsec:mllm_analysis}, we extract the last text token representation from the final decoder layer as the snippet-level representation, where anomaly-relevant and context-dependent information is most discriminative. This representation is then fed into an anomaly head to predict a snippet-level anomaly score. Under video-level supervision, the anomaly head is optimized with the context-aware learning strategy described in Sec.~\ref{subsec:camil}.

\paragraph{Token pruning for VAD.}
Although the pre-trained MLLM provides contextually discriminative representations, its self-attention incurs quadratic computational complexity as the visual sequence length increases. We therefore reduce the visual sequence through two complementary pruning stages without introducing additional trainable parameters. First, \textit{temporal redundancy pruning} removes repetitive visual tokens across frames. For each spatial patch index $p$, the patch token at the first frame is initialized as the anchor token, and we compare it with the token at a subsequent frame using cosine similarity: 
\begin{equation} s_{l,p} = \frac{ \left\langle f_{V,a}^{p},\, f_{V,l}^{p} \right\rangle }{\left\| f_{V,a}^{p} \right\|\left\| f_{V,l}^{p} \right\|},
\end{equation}
where $f_{V,a}^{p}$ denotes the current anchor token at patch index $p$. If $s_{l,p}$ exceeds a threshold $\tau$, $f_{V,l}^{p}$ is considered temporally redundant and discarded. Otherwise, it is retained and becomes the new anchor. This operation reduces the original $L \times P$ tokens to $K$ tokens ($K \leq L \times P$) that preserve the contextual information. Second, \textit{anomaly-aware semantic pruning} further compresses the temporally retained tokens into a compact set that emphasizes anomaly-relevant visual content. We compute the cosine similarity between each retained visual token and the embedding of the \textit{``anomaly''} token in the generic prompt, leveraging the vision-language alignment of the pre-trained MLLM. The top-$R$ visual tokens with the highest similarity are retained, yielding $f_V^{\mathrm{pruned}} \in \mathbb{R}^{R \times d}$, where $R \ll L \times P$. This allows the language model to process a compact set of visual tokens while preserving the contextual information required for anomaly detection. A detailed algorithm and illustration of the two-stage token pruning process are provided in the supplementary materials.

\subsection{Context-Aware Multiple Instance Learning}
\label{subsec:camil}
To provide supervision to context-dependent abnormal snippets that can be missed by the standard MIL loss, we require a criterion that identifies such snippets during training, when only video-level labels are available. Motivated by the results in Fig.~\ref{fig:mllm_encoder}(b), where normal- and abnormal-context representations of the same event become increasingly separated in deeper layers, we examine how the representation of each snippet in an abnormal video is updated across decoder layers relative to other snippets within the same video. We introduce Cumulative Deviation (CD) to quantify differences in their layer-wise representation update directions. We then verify whether CD identifies context-dependent abnormal snippets and use it to select snippets for context-aware supervision.

\paragraph{Cumulative Deviation.}
Since snippets within the same abnormal video typically share common visual context, such as the scene and viewpoint, we use their common layer-wise update behavior to define a video-specific representative update direction at each decoder layer. CD then measures the cumulative directional difference between each snippet's layer-wise update direction and the video-specific representative update direction across decoder layers. Let $h_{v,i}^{l}$ denote the last text token representation of the $i$-th snippet in abnormal video $v$ at the $l$-th decoder layer. We first define its normalized layer-wise update direction as
\begin{equation}
\Delta_{v,i}^{l}=\frac{h_{v,i}^{l}-h_{v,i}^{l-1}}{\left\lVert h_{v,i}^{l}-h_{v,i}^{l-1}\right\rVert_{2}+\epsilon}.
\label{eq:update}
\end{equation}
At each decoder layer $l$, we average the update directions of all $T$ snippets and normalize the resulting vector to obtain the video-specific representative update direction $\mu_{v}^{l}$:
\begin{equation}
\bar{\Delta}_{v}^{l}=\frac{1}{T}\sum_{j=1}^{T}\Delta_{v,j}^{l},\qquad 
\mu_{v}^{l}=\frac{\bar{\Delta}_{v}^{l}}{\left\lVert\bar{\Delta}_{v}^{l}\right\rVert_{2}+\epsilon}.
\label{eq:reference}
\end{equation}
We then define CD by accumulating the cosine distance between each snippet's update direction $\Delta_{v,i}^{l}$ and the video-specific representative update direction $\mu_{v}^{l}$ over $L$ decoder-layer transitions:
\begin{equation}
\mathrm{CD}_{v,i}=\sum_{l=1}^{L}\left[1-\cos\!\left(\Delta_{v,i}^{l},\mu_{v}^{l}\right)\right],
\label{eq:cd}
\end{equation}
where $\cos(\cdot,\cdot)$ denotes cosine similarity, with a higher value indicating closer directional alignment in the embedding space. Accordingly, a larger $\mathrm{CD}_{v,i}$ indicates that the snippet's update directions increasingly differ from the video-specific representative update directions across decoder layers.

\begin{figure}[!t]
  \centering
  \includegraphics[width=1.0\columnwidth]{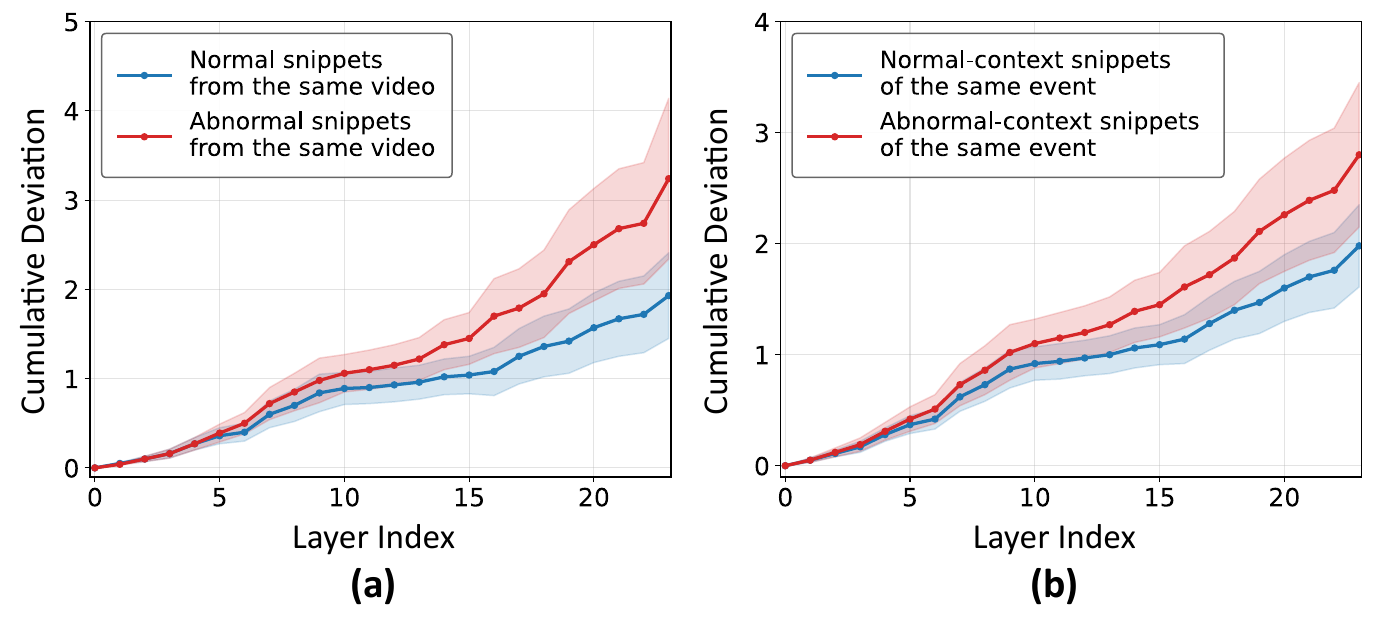}
  \caption{Cumulative deviation across decoder layers for (a) normal and abnormal snippets from the same video and (b) normal- and abnormal-context snippets from the same event, where abnormal(-context) snippets consistently show higher deviation in deeper layers.}
  \label{fig:cd}
\end{figure}

\paragraph{Verification of Cumulative Deviation.}
We examine whether CD provides a discriminative signal for context-dependent abnormal snippets using CueBench~\cite{yu2026cuebench}. As shown in Fig.~\ref{fig:cd}(a), normal and abnormal snippets within the same video exhibit similar CD values in early layers, but the gap progressively widens in deeper layers, with abnormal snippets showing higher CD values. We further compare normal- and abnormal-context snippets of the same event to verify whether the difference is caused by context rather than event identity. In Fig.~\ref{fig:cd}(b), abnormal-context snippets again exhibit higher CD values, indicating that these higher values reflect the context surrounding the event rather than the event itself. These results support CD as a criterion for selecting context-dependent abnormal snippets that can be missed by the MIL loss.

\paragraph{Context-Aware MIL Loss.}
Based on the verification, we propose a Context-Aware MIL (CA-MIL) loss that incorporates CD-based selection into standard MIL. For each abnormal video $v^{a}$, CA-MIL selects the top-$k$ snippets according to CD, independently of their anomaly scores:
\begin{equation}
\mathcal{I}_{\mathrm{CD}}^{k}(v^{a})
=
\mathrm{TopK}_{k}
\left(\{\mathrm{CD}_{v^{a},i}\}_{i=1}^{T}\right).
\label{eq:selection}
\end{equation}
Together with the standard MIL score-based set $\mathcal{I}_{\mathrm{MIL}}^{k}(v^{a})$, the CA-MIL objective is defined as:
\begin{equation}
\begin{aligned}
&\mathcal{L}_{\mathrm{CA\text{-}MIL}}(v^{n},v^{a}) = -\frac{1}{T}\sum_{i=1}^{T} \log(1-s_{v^{n},i}) \\
&\qquad -\frac{1}{k}\left( \sum_{i\in\mathcal{I}_{\mathrm{MIL}}^{k}(v^{a})}\log s_{v^{a},i} + \lambda\sum_{i\in\mathcal{I}_{\mathrm{CD}}^{k}(v^{a})}\log s_{v^{a},i} \right),
\end{aligned}
\label{eq:camil}
\end{equation}
where $v^{n}$ and $v^{a}$ denote normal and abnormal videos, $T$ is the number of snippets, $k$ is the selection size, $s_{v,i}$ is the anomaly score, $\mathcal{I}_{\mathrm{MIL}}^{k}(v^{a})$ contains the $k$ highest-scoring snippets, $\mathcal{I}_{\mathrm{CD}}^{k}(v^{a})$ is defined in Eq.~\ref{eq:selection}, and $\lambda$ weights the CD-based supervision. The MIL term preserves standard multiple instance learning, while the CD term supervises context-dependent abnormal snippets missed by the MIL top-$k$ selection, guiding the anomaly head toward a context-dependent decision boundary.

\section{Experiments}
\subsection{Experimental Setup}
\paragraph{Datasets.}
To evaluate Video Anomaly Detection (VAD) under label shift, we primarily use CueBench~\cite{yu2026cuebench}, a video anomaly understanding benchmark designed to evaluate context-dependent anomaly semantics. CueBench contains 32 event categories, consisting of 18 absolute anomaly events that are consistently abnormal and 14 conditional events whose labels vary between normal and abnormal depending on the context. The explicit normal- and abnormal-context instances of these conditional events, together with their temporal annotations, enable us to construct controlled train-time and test-time label shift settings and systematically evaluate context-dependent VAD. We additionally evaluate on four VAD benchmarks: UCF-Crime (UCF)~\cite{Sultani_2018_CVPR}, XD-Violence (XD)~\cite{wu2020not}, LAD~\cite{wan2021anomaly}, and TAD~\cite{lv2021localizing}, which cover diverse anomaly definitions and surveillance environments. These benchmarks contain abnormal videos corresponding to conditional events in CueBench, allowing us to further evaluate both test-time and train-time label shift across diverse environments beyond the controlled CueBench setting.

\paragraph{Evaluation metrics.}
Following the standard VAD evaluation protocol~\cite{Sultani_2018_CVPR}, we use the area under the frame-level ROC curve (AUC) to evaluate train-time label shift and the normal-to-abnormal setting of test-time label shift. For the abnormal-to-normal setting, we report the false positive rate at a score threshold of 0.5 (FPR@0.5), which measures how often the model still misclassifies a test-time normal event as anomalous. To measure efficiency, we additionally report latency and FLOPs.

\paragraph{Implementation details.}
CORE-VAD adopts InternVL3-1B~\cite{zhu2025internvl3}, which combines an InternViT-300M-448px-V2.5~\cite{Chen_2024_CVPR} vision encoder with a Qwen2.5-0.5B~\cite{qwen2.5} language model. We optimize the anomaly head with AdamW (learning rate $5 \times 10^{-4}$, weight decay $1 \times 10^{-4}$).  We set the temporal redundancy threshold to $\tau = 0.99$ and retain $R = 512$ visual tokens. For CA-MIL, we set the loss weight $\lambda$ and the number of selected snippets $k$ to 0.2 and 4, respectively.

\subsection{Quantitative Results}
\label{sec:quantitative_results}
\paragraph{Label shift evaluation on CueBench.}
Table~\ref{tab:cuebench_train_time_label_shift} shows the performance of CORE-VAD and existing MIL-based WSVAD methods under controlled label shift settings constructed from the conditional events of CueBench~\cite{yu2026cuebench}. For test-time label shift, $N\!\rightarrow\!A$ ($A\!\rightarrow\!N$) denotes the setting where each event is observed only as normal (abnormal) during training and evaluated as abnormal (normal) under a different context at test time. For train-time label shift, $N\!+\!A$ includes both normal- and abnormal-context videos of the same event during training. Under test-time label shift, CORE-VAD w/o CA-MIL achieves 73.01 AUC on $N\!\rightarrow\!A$ and 8.33 FPR@0.5 on $A\!\rightarrow\!N$, outperforming existing MIL-based WSVAD methods. This result shows that the pre-trained MLLM provides representations that better encode contextual differences of the same event under label shift. Adding CA-MIL loss further improves performance to 75.56 AUC and 6.68 FPR@0.5, indicating that its additional supervision helps the anomaly head assign anomaly scores based on the contextual information encoded by the pre-trained MLLM. The effectiveness of CA-MIL loss becomes more pronounced under train-time label shift ($N\!+\!A$), where existing MIL-based WSVAD methods are particularly vulnerable. In contrast, CORE-VAD achieves 80.15 AUC under train-time label shift. This result supports the effectiveness of CA-MIL loss in explicitly supervising context-dependent abnormal snippets that can be missed by the standard MIL.

\begin{table}[t]
\centering
\small
\setlength{\tabcolsep}{1.2mm}
\begin{tabular}{lccc}
\toprule
\textbf{Method}
& \textbf{\makecell{$\boldsymbol{N \rightarrow A}$\\AUC (\%)}}
& \textbf{\makecell{$\boldsymbol{A \rightarrow N}$\\FPR@0.5}}
& \textbf{\makecell{$\boldsymbol{N {+} A}$\\AUC (\%)}} \\
\midrule
DeepMIL~\citeyearpar{Sultani_2018_CVPR}     & 51.21 & 32.39 & 54.01 \\
RTFM~\citeyearpar{tian2021weakly}           & 52.13 & 29.22 & 54.34 \\
MGFN~\citeyearpar{chen2023mgfn}             & 52.36 & 26.65 & 59.46 \\
UMIL~\citeyearpar{lv2023unbiased}            & 54.50 & 24.10 & 60.71 \\
VadCLIP~\citeyearpar{wu2024vadclip}          & 60.09 & 19.41 & 66.54 \\
Holmes-VAU~\citeyearpar{zhang2025holmes}     & 59.17 & 20.34 & 65.76 \\
DSANet~\citeyearpar{yin2026learning}         & 63.69 & 17.87 & 67.09 \\
\midrule
\textbf{CORE-VAD w/o CA-MIL}                        & \underline{73.01} & \underline{8.33} & \underline{73.94} \\
\rowcolor{gray!25}
\textbf{CORE-VAD}                 & \textbf{75.56} & \textbf{6.68} & \textbf{80.15} \\
\bottomrule
\end{tabular}
\caption{Label shift evaluation on CueBench. Best result is \textbf{bolded} and second-best result is \underline{underlined}.}
\label{tab:cuebench_train_time_label_shift}
\end{table}

\paragraph{Label shift evaluation on VAD benchmarks.}
To further evaluate label shift beyond CueBench, we report label shift performance on four public VAD benchmarks in Table~\ref{tab:cross_domain_label_shift}. We train each method on CueBench while varying whether normal- and abnormal-context videos of the conditional events corresponding to each target VAD benchmark are included during training. For test-time label shift, only normal-context videos of the corresponding event are used for training, whereas train-time label shift uses both normal- and abnormal-context videos. The trained models are then evaluated on abnormal Shooting videos from UCF~\cite{Sultani_2018_CVPR} and XD~\cite{wu2020not}, Dropping videos from LAD~\cite{wan2021anomaly}, and Crossing Road videos from TAD~\cite{lv2021localizing}. Across both test-time and train-time label shift settings, CORE-VAD consistently outperforms existing MIL-based WSVAD methods on all four VAD benchmarks. These results demonstrate that our MLLM encoder effectively captures context-dependent anomaly information across diverse VAD environments, while CA-MIL provides additional supervision for context-dependent abnormal snippets, particularly under train-time label shift.

\paragraph{CA-MIL loss with existing MIL-based WSVAD methods.}
We further apply CA-MIL loss to existing MIL-based WSVAD methods under train-time label shift (Table~\ref{tab:camil_plugin}). CA-MIL consistently improves all evaluated methods, demonstrating that its context-aware supervision can complement different MIL-based objectives. However, these gains are smaller than the improvement achieved with CORE-VAD. This gap is consistent with our representation analysis in Sec.~\ref{subsec:mllm_analysis}: while CA-MIL provides additional supervision to context-dependent abnormal snippets, effectively distinguishing such snippets also requires representations that encode their contextual differences. The pre-trained MLLM provides such representations, enabling CORE-VAD to more effectively exploit the supervision provided by CA-MIL.

\begin{table}[t]
\centering
\small
\setlength{\tabcolsep}{0.15mm}
\begin{tabular}{llcccc}
\toprule
\multirow{2}{*}{\textbf{\makecell{Label\\Shift}}}
& \multirow{2}{*}{\textbf{Method}}
& \multicolumn{1}{c}{\textbf{UCF}}
& \multicolumn{1}{c}{\textbf{XD}}
& \multicolumn{1}{c}{\textbf{LAD}}
& \multicolumn{1}{c}{\textbf{TAD}} \\
\cmidrule(lr{0.5pt}){3-3}
\cmidrule(lr{0.5pt}){4-4}
\cmidrule(lr{0.5pt}){5-5}
\cmidrule(lr{0.5pt}){6-6}
&
& \multicolumn{1}{c}{\textbf{Shooting}}
& \multicolumn{1}{c}{\textbf{Shooting}}
& \multicolumn{1}{c}{\textbf{Dropping}}
& \multicolumn{1}{c}{\textbf{Crossing}} \\
\midrule

\multirow{7}{*}{\makecell{\textbf{Test-}\\\textbf{time}\\$(N\!\rightarrow\!A)$}}
& DeepMIL \citeyearpar{Sultani_2018_CVPR}   & 62.41 & 65.73 & 60.18 & 56.87 \\
& RTFM \citeyearpar{tian2021weakly}         & 63.58 & 66.64 & 60.91 & 57.96 \\
& UMIL \citeyearpar{lv2023unbiased}         & 67.14 & 69.21 & 62.83 & 61.72 \\
& VadCLIP \citeyearpar{wu2024vadclip}       & 71.26 & 72.88 & 66.02 & 65.91 \\
& DSANet \citeyearpar{yin2026learning}      & 72.63 & 74.07 & 67.48 & 67.19 \\
& \textbf{CORE-VAD$^\dagger$} 
& \underline{75.91} & \underline{78.16} & \underline{71.75} & \underline{70.33} \\
& \cellcolor{gray!25}\textbf{CORE-VAD}
& \cellcolor{gray!25}\textbf{79.29}
& \cellcolor{gray!25}\textbf{80.96}
& \cellcolor{gray!25}\textbf{74.02}
& \cellcolor{gray!25}\textbf{73.94} \\

\midrule

\multirow{7}{*}{\makecell{\textbf{Train-}\\\textbf{time}\\$(N\!+\!A)$}}
& DeepMIL \citeyearpar{Sultani_2018_CVPR}   & 66.08 & 69.01 & 66.54 & 60.06 \\
& RTFM \citeyearpar{tian2021weakly}         & 66.92 & 69.97 & 66.90 & 61.11 \\
& UMIL \citeyearpar{lv2023unbiased}         & 70.33 & 71.64 & 68.27 & 64.67 \\
& VadCLIP \citeyearpar{wu2024vadclip}       & 75.19 & 76.84 & 73.01 & 69.77 \\
& DSANet \citeyearpar{yin2026learning}      & 75.28 & 76.90 & 73.48 & 70.83 \\
& \textbf{CORE-VAD$^\dagger$} 
& \underline{79.17} & \underline{81.02} & \underline{77.75} & \underline{74.00} \\
& \cellcolor{gray!25}\textbf{CORE-VAD}
& \cellcolor{gray!25}\textbf{83.30}
& \cellcolor{gray!25}\textbf{85.16}
& \cellcolor{gray!25}\textbf{81.22}
& \cellcolor{gray!25}\textbf{80.81} \\

\bottomrule
\end{tabular}
\caption{Label shift evaluation on VAD benchmarks. We report AUC (\%). $^\dagger$ denotes CORE-VAD without CA-MIL.}
\label{tab:cross_domain_label_shift}
\end{table}

\begin{table}[t]
\centering
\small
\setlength{\tabcolsep}{1.1mm}
\begin{tabular}{lcccc}
\toprule
\textbf{Method}
& \textbf{Backbone}
& \textbf{w/o CA-MIL}
& \textbf{w/ CA-MIL}
& \textbf{$\Delta$} \\
\midrule
DeepMIL~\citeyearpar{Sultani_2018_CVPR}
& I3D & 54.01 & 55.29 & 1.28 \\

RTFM~\citeyearpar{tian2021weakly}
& I3D & 54.34 & 55.85 & 1.51 \\

UMIL~\citeyearpar{lv2023unbiased}
& I3D & 60.71 & 62.49 & 1.78 \\

VadCLIP~\citeyearpar{wu2024vadclip}
& CLIP & 66.54 & 68.99 & 2.45 \\

DSANet~\citeyearpar{yin2026learning}
& CLIP & 67.09 & 70.17 & 3.08 \\

\rowcolor{gray!25}
CORE-VAD
& MLLM & 73.94 & 80.15 & 6.21 \\
\bottomrule
\end{tabular}
\caption{Effect of applying CA-MIL to existing WSVAD methods under the train-time label shift on CueBench.}
\label{tab:camil_plugin}
\end{table}

\subsection{Ablation Study}
\begin{table}[t]
\centering
\small
\setlength{\tabcolsep}{0.3pt}
\begin{tabular}{@{}lcccccc@{}}
\toprule
\textbf{Models}
& \textbf{\makecell{Retain\\Ratio}}
& \textbf{\makecell{Latency\\(ms)}}
& \textbf{\makecell{FLOPs\\(G)}}
& \textbf{\makecell{$\boldsymbol{N\!\rightarrow\!A}$\\AUC}}
& \textbf{\makecell{$\boldsymbol{A\!\rightarrow\!N}$\\FPR@0.5}}
& \textbf{\makecell{$\boldsymbol{N{+}A}$\\AUC}} \\
\midrule

\multirow{2}{*}{Videollama3-2B}
& 100\% & 660 & 5754 & 73.89 & 7.61 & 78.31 \\
& 25\%  & 237 & 1556 & 73.75 & 7.97 & 78.13 \\
\midrule

\multirow{2}{*}{Qwen3-VL-2B}
& 100\% & 741 & 6466 & 75.87 & 6.67 & 79.30 \\
& 25\%  & 258 & 1691 & 74.24 & 7.07 & 78.87 \\
\midrule

\multirow{2}{*}{InternVL3-1B}
& 100\% & 230 & 2008 & 77.02 & 5.88 & 81.21 \\
& \cellcolor{gray!25}25\% & \cellcolor{gray!25}120 & \cellcolor{gray!25}784 & \cellcolor{gray!25}75.56 & \cellcolor{gray!25}6.68 & \cellcolor{gray!25}80.15 \\

\midrule
\multirow{2}{*}{InternVL3-8B}
& 100\% & 3301 & 28797 & 77.19 & 6.30 & 81.22 \\
& 25\%  & 1169 & 7667 & 76.33 & 6.59 & 80.83 \\

\bottomrule
\end{tabular}
\caption{Generalization across MLLM backbones with and without token pruning under label shifts on CueBench.}
\label{tab:backbone_generalization}
\end{table}

\paragraph{Generalization across MLLM backbones.}
We examine whether CORE-VAD generalizes across different MLLM backbones and whether our token pruning remains effective across them (Table~\ref{tab:backbone_generalization}). We evaluate multiple MLLM models, including VideoLLaMA3-2B~\cite{zhang2025videollama}, Qwen3-VL-2B~\cite{bai2025qwen3}, and InternVL3~\cite{zhu2025internvl3} at different scales (1B and 8B) under label shift. Across different backbones and model scales, CORE-VAD consistently achieves strong performance across all label shift settings, indicating that our discriminative use of MLLMs is not tied to a specific backbone architecture. Notably, scaling InternVL3 from 1B to 8B provides only marginal performance gains, suggesting that a compact 1B MLLM already provides sufficiently discriminative contextual representations for our encoder formulation. Moreover, retaining only 25\% of the visual tokens consistently reduces latency and FLOPs across all MLLM backbones while preserving label shift performance. These results demonstrate that both our discriminative MLLM encoding and token pruning generalize across different MLLM architectures, while supporting InternVL3-1B as an effective baseline backbone with a favorable accuracy--efficiency trade-off.

\begin{table}[t]
\centering
\small
\setlength{\tabcolsep}{1.3mm}
\begin{tabular}{lcccc}
\toprule
\textbf{\makecell{LM\\Layer}}
& \textbf{\makecell{Silhouette\\Score}}
& \textbf{\makecell{$\boldsymbol{N \rightarrow A}$\\AUC (\%)}}
& \textbf{\makecell{$\boldsymbol{A \rightarrow N}$\\FPR@0.5}}
& \textbf{\makecell{$\boldsymbol{N {+} A}$\\AUC (\%)}} \\
\midrule
Early (1)   & 0.13 & 63.20 & 17.88 & 68.90 \\
Middle (13) & 0.33 & 70.39 & 11.02 & 76.11 \\
\rowcolor{gray!25}
Last (24)   & 0.56 & 75.56 & 6.68 & 80.15 \\
\bottomrule
\end{tabular}
\caption{Layer-wise comparison of the last text token representation from early (1), middle (13), and last (24) Language Model (LM) layers under label shifts on CueBench.}
\label{tab:lm_layer_ablation}
\end{table}
\paragraph{Effect of LM layer.}
We examine how the Language Model (LM) layer used for the snippet representation affects label shift performance. Following the representation analysis in Fig.~\ref{fig:mllm_encoder}, we extract the last text token representation from the early, middle, and last LM layers and feed it to the anomaly head. As shown in Table~\ref{tab:lm_layer_ablation}, performance consistently improves with deeper layers across all label shift settings. This result shows that deeper LM layers encode more discriminative contextual information and supports our use of the last-layer representation in CORE-VAD.

\subsection{Qualitative Results}
\label{sec:qualitative_results}
\begin{figure} 
	\centering
	\includegraphics[width = 1.0 \linewidth]{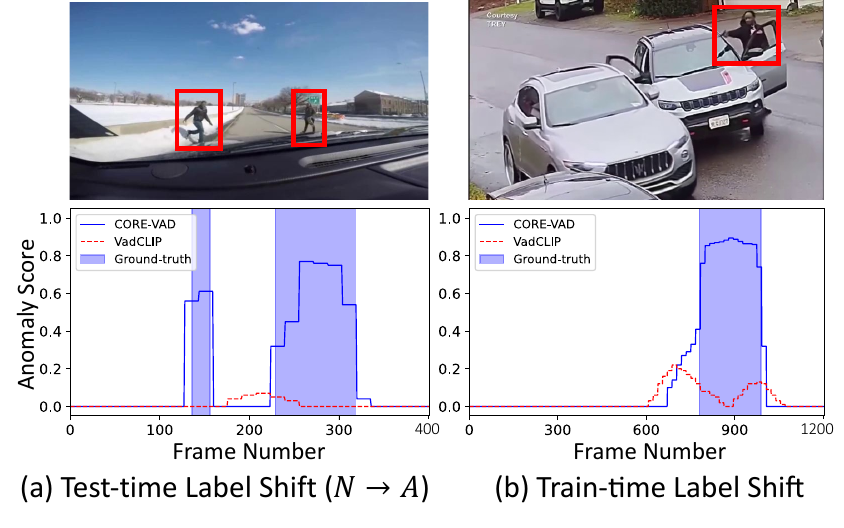}
	\caption{Visualization of VAD results under label shifts.}
	\label{fig:vad_line_plot} 
\end{figure}

\paragraph{VAD results under label shift.}
We compare the performance of CORE-VAD and the MIL-based WSVAD method VadCLIP~\cite{wu2024vadclip} under label shift (Fig.~\ref{fig:vad_line_plot}). Figure~\ref{fig:vad_line_plot}(a) visualizes the frame-level anomaly scores for a TAD video~\cite{lv2021localizing} containing the abnormal event \texttt{"Crossing Road"} under test-time label shift. Figure~\ref{fig:vad_line_plot}(b) visualizes the scores for a CueBench video~\cite{yu2026cuebench} containing the abnormal event \texttt{"Shooting"} under train-time label shift. In both settings, VadCLIP assigns low scores within the abnormal intervals, whereas CORE-VAD produces consistently high scores aligned with the ground truth while maintaining low scores outside the intervals. These results show that the standard MIL loss is vulnerable to label shift, whereas CORE-VAD mitigates this issue by leveraging the contextual understanding of a pre-trained MLLM for both discriminative encoding and context-aware supervision.

\begin{figure} 
	\centering
	\includegraphics[width = 1.0 \linewidth]{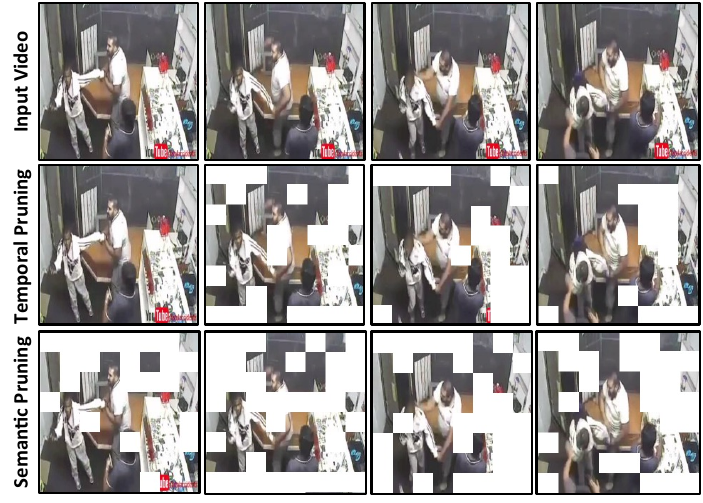}
	\caption{Visualization of retained visual tokens at each stage.}
	\label{fig:pruning_qualitative_results} 
\end{figure}

\paragraph{Visualization of token pruning.}
Figure~\ref{fig:pruning_qualitative_results} visualizes the tokens retained by the two-stage pruning process, where removed tokens are masked in white. Temporal redundancy pruning removes repetitive background regions while preserving dynamic events and surrounding context. Anomaly-aware semantic pruning further retains visual regions relevant to anomaly detection. These results show that our pruning strategy reduces redundant tokens while preserving contextual information for anomaly detection under label shift.

\section{Conclusion}
In this work, we have identified context-dependent label shift in weakly supervised video anomaly detection in both its test-time and train-time forms. To address these challenges, we have proposed CORE-VAD with a pre-trained MLLM encoder and parameter-free token pruning, and have introduced CA-MIL to explicitly supervise context-dependent abnormal snippets that can be missed by the standard MIL loss. Extensive experiments across multiple VAD benchmarks have demonstrated the effectiveness and efficiency of CORE-VAD under both label-shift settings.

\section*{Acknowledgments}
This work was supported by the Technology development Program (RS-2025-25442747) funded by the Ministry of SMEs and Startups (MSS, Korea) and the MSIT (Ministry of Science and ICT), Korea, under the Graduate School of Virtual Convergence support program (IITP-2024-RS-2024-00418847) supervised by the IITP (Institute for Information \& Communications Technology Planning \& Evaluation).

\bibliography{aaai2027}

\clearpage

\twocolumn[
\begin{center}
    {\LARGE\bfseries Supplementary Material}
\end{center}
\vspace{1em}
]

\appendix
\setcounter{section}{0}

\section{Detailed Experimental Setup}
\label{sec:supple_A}

\subsection{Datasets}
\begin{figure}[t!]
    \centering
    \includegraphics[width=0.9\linewidth]{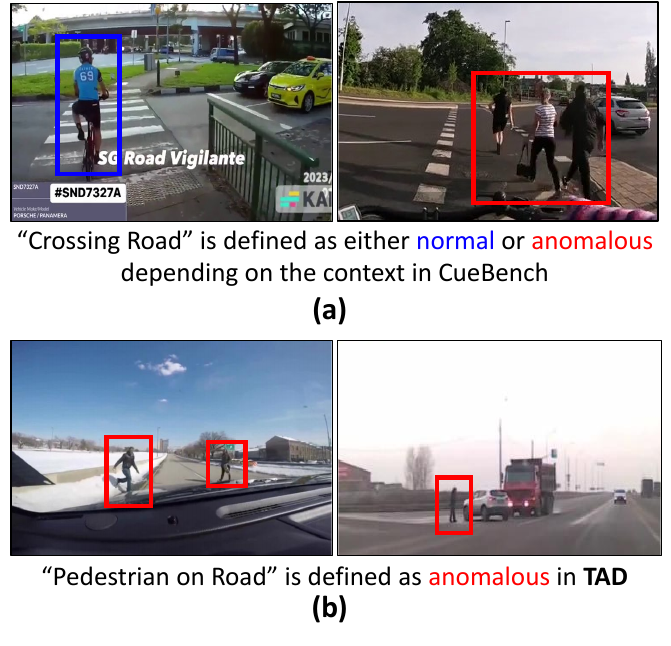}
\caption{Examples of label shift across VAD benchmarks.}
    \label{fig:supple_dataset} 
\end{figure}

We evaluate CORE-VAD under test-time and train-time label shift using CueBench~\cite{yu2026cuebench} and four public Video Anomaly Detection (VAD) benchmarks: UCF-Crime (UCF)~\cite{Sultani_2018_CVPR}, XD-Violence (XD)~\cite{wu2020not}, LAD~\cite{wan2021anomaly}, and TAD~\cite{lv2021localizing}. Table~\ref{tab:dataset} summarizes the abnormal events defined in each dataset. CueBench is designed to evaluate anomalies whose labels depend on contextual information. It contains 18 \emph{absolute anomaly} events, which remain abnormal regardless of context, and 14 \emph{conditional anomaly} events, which can be either normal or abnormal depending on their surrounding contexts (Fig.~\ref{fig:supple_dataset} (a)). These paired normal- and abnormal-context instances allow us to construct controlled test-time and train-time label-shift settings. We additionally evaluate CORE-VAD on the four VAD benchmarks to further examine both test-time and train-time label shift across diverse environments beyond the controlled CueBench setting. UCF and XD contain crime- and violence-related anomalies, while LAD covers abnormal events in daily surveillance scenes and TAD focuses on traffic anomalies. In particular, the \textit{Shooting} events in UCF and XD correspond to \textit{Shooting Gun} in CueBench, \textit{Drop} in LAD corresponds to \textit{Dropping}, and \textit{Pedestrian on Road} in TAD corresponds to \textit{Crossing Road} (Fig.~\ref{fig:supple_dataset} (b)). Although these events are defined as abnormal in the VAD benchmarks, their counterparts in CueBench are conditional normal under a different context. Therefore, VAD models should consider contextual information rather than relying solely on the event itself.

\subsection{Dataset Construction for Label Shift}
\noindent\textbf{Test-time Label Shift.} We construct two experiments to evaluate test-time label shift, where the label of an event changes between training and test time. In the first experiment (Table 1 of the main paper), both training and evaluation are conducted on CueBench. For the $\boldsymbol{A \rightarrow N}$ setting, we exclude the conditional normal videos of a target event from training and train the model using only its conditional abnormal videos. At test time, we evaluate the model exclusively on the conditional normal videos of that event to examine whether it can correctly classify the event as normal under a normal context, despite being trained only on its abnormal context. The $\boldsymbol{N \rightarrow A}$ setting follows the reverse protocol: we train the model using only the conditional normal videos of a target event and evaluate it exclusively on its conditional abnormal videos, examining whether it can correctly classify the event as abnormal under an abnormal context. In the second experiment (Table 2 of the main paper), we train the model on CueBench and evaluate it on the four public VAD benchmarks that contain events corresponding to CueBench's conditional anomaly events. For each VAD benchmark, we train the model on CueBench while excluding the conditional abnormal videos of the corresponding event, using only its conditional normal videos, following the same $\boldsymbol{N \rightarrow A}$ protocol as above. The trained model is then evaluated on the test videos of the corresponding event from the VAD benchmark, in which the event occurs under an abnormal context by the benchmark's definition.

\begin{table}[t]
\centering
\setlength{\tabcolsep}{1.0mm}
{
\small
\resizebox{0.48\textwidth}{!}{
\begin{tabular}{l l p{7.2cm}}
\toprule
\textbf{Dataset} & \textbf{Anomaly type} & \textbf{Abnormal events} \\
\midrule

\multirow{2}{*}{CueBench}
& \makecell[tl]{Absolute \\ Anomaly} &
Arrest, Brawl, Clash, Drowning, Explosion, Falling Down,
Fire Incident, Injury, Intruding, Jumping Queue, Panic,
Protest, Robbery, Scuffle, Stampede Accident, Theft,
Traffic Accident, Vandalism \\
\cmidrule(lr){2-3}

& \makecell[tl]{Conditional \\ anomaly} &
Climbing, Crossing Road, Cycling, Drinking Alcohol,
Driving Car, Dropping, Fishing, Motorcycling,
Playing With Water, Setting Off Fireworks,
Shooting Gun, Sleeping, Smoking, Throwing Rubbish \\
\midrule

UCF-Crime
& Anomaly &
Abuse, Arrest, Arson, Assault, Accident, Burglary, Explosion,
Fighting, Robbery, Shooting, Stealing, Shoplifting,
Vandalism \\
\midrule

XD-Violence
& Anomaly &
Abuse, Car Accident, Explosion, Fighting, Riot,
Shooting \\
\midrule

LAD
& Anomaly &
Crash, Crowd, Fighting, Fire, Thieving, Violence,
Drop, Falling, Hurt, Panic, Fall Into Water,
Loitering, Trampled \\
\midrule

TAD
& Anomaly &
Vehicle Accidents, Pedestrian on Road, Illegal Turns,
Illegal Occupations, Road Spills, Retrograde Motion \\
\bottomrule
\end{tabular}
}
\vspace{1mm}
\caption{\fontsize{10}{12}\selectfont
Abnormal event of CueBench and VAD benchmarks.}
\label{tab:dataset}
}
\end{table}

\noindent\textbf{Train-time Label Shift.} To construct the train-time label shift ($\boldsymbol{N {+} A}$) setting, we conduct two experiments analogous to those used for test-time label shift. In the first experiment (Table 1 of the main paper), we train the model on CueBench using both the conditional normal and conditional abnormal videos of each event, so that the same event is associated with different anomaly labels depending on its context during training. The model is then evaluated on both the conditional normal and conditional abnormal videos of CueBench, measuring whether it can correctly distinguish the context-dependent anomaly label of the same event. In the second experiment (Table 2 of the main paper), we train the model on CueBench using both the conditional normal and conditional abnormal videos of the event corresponding to each VAD benchmark, following the same protocol as above. The trained model is then evaluated on the test videos of the corresponding event from the target VAD benchmark, in which the event occurs under an abnormal context.

\subsection{Implementation Details}
We additionally describe the framework configuration of CORE-VAD. We adopt InternVL3-1B~\cite{zhu2025internvl3} as a frozen MLLM encoder throughout training and inference. Since the language model of InternVL3-1B is a decoder-only architecture with causal self-attention, only the last token can attend to all preceding visual and text tokens, making its representation a natural aggregation of the entire input sequence~\cite{jiang2024interpreting, wang2023label}. Motivated by this property, we adopt the last text token representation as the snippet-level representation. Finally, we use the last text token representation from the last decoder layer, as our analysis in Sec.3.1 of the main paper shows that it encodes the most discriminative context-dependent information among all decoder layers. This representation is passed to a lightweight anomaly head consisting of a two-layer MLP, which is the only trainable component of CORE-VAD. Unless otherwise specified, all experiments reported in this paper and supplementary material are conducted with a token retain ratio of 25\%, obtained by our two-stage token pruning strategy.

\section{Analyzing MLLMs for VAD}
\label{sec:supple_B}

\subsection{t-SNE Visualization of the pre-trained MLLM Representations}
\begin{figure}[t]
    \centering
    \includegraphics[width=1.0\linewidth]{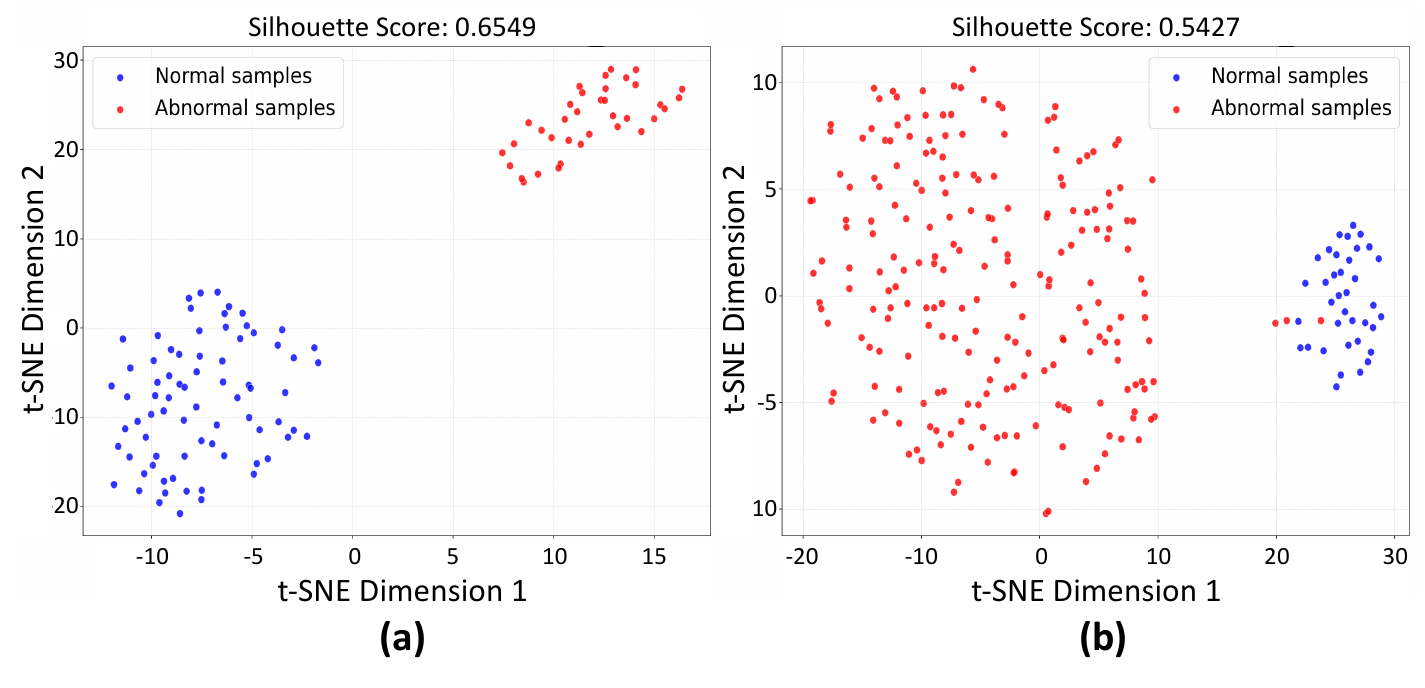}
    \caption{t-SNE visualization of the last text token representations extracted from the last language model decoder layer.}
    \label{fig:supple_tsne} 
\end{figure}

We provide t-SNE~\cite{van2008visualizing} visualizations of the last text token representations extracted from the last Language Model (LM) decoder layer of the pre-trained MLLM (InternVL3-1B~\cite{zhu2025internvl3}) in Fig.~\ref{fig:supple_tsne}. Figure~\ref{fig:supple_tsne}(a) visualizes normal and abnormal snippets randomly sampled from the same abnormal video in UCF-Crime~\cite{Sultani_2018_CVPR}. Although these snippets share the same visual context, we observe that they form two clearly separated clusters depending on whether an anomalous event occurs, with a Silhouette score~\cite{rousseeuw1987silhouettes} of 0.6549. Figure~\ref{fig:supple_tsne}(b) further visualizes normal- and abnormal-context snippets containing the conditional event \textit{Smoking} from CueBench~\cite{yu2026cuebench}. Despite corresponding to the same event, the two groups of snippets form well-separated clusters according to their surrounding context, achieving a Silhouette score of 0.5427. Since all snippets are initialized with the same text embeddings before being processed by the language model, these results suggest that the contextual reasoning capability of the MLLM helps transform them into more discriminative representations that reflect the surrounding context.

\begin{table}[t]
\centering
\setlength{\tabcolsep}{1.5mm}
{
\small
\resizebox{0.48\textwidth}{!}{
\begin{tabular}{c m{5.5cm} @{\hspace{3mm}} c @{\hspace{2.7mm}} c @{\hspace{2.3mm}} c}
\toprule
& \textbf{Text prompt template} 
& \textbf{\makecell{$\boldsymbol{N \rightarrow A}$\\AUC (\%)}} 
& \textbf{\makecell{$\boldsymbol{A \rightarrow N}$\\FPR@0.5}} 
& \textbf{\makecell{$\boldsymbol{N {+} A}$\\AUC (\%)}} \\
\midrule
(a) & \promptbox{\textit{``What season does this scene represent?''}} 
& 62.19 & 21.47 & 66.64 \\
\midrule
(b) & \promptbox{\textit{``Describe what is happening in this video.''}} 
& 68.20 & 13.48 & 71.20 \\
\midrule
\multirow{2}{*}{(c)} & \promptbox{\textit{``Is there any unusual activity in this video that indicates an anomaly?''}} 
& \multirow{2}{*}{\underline{75.39}} & \multirow{2}{*}{\textbf{6.51}} & \multirow{2}{*}{\underline{79.98}} \\
\midrule
\multirow{2}{*}{(d)} & \promptbox{\textit{``You are an anomaly detection expert.\\
Does this video contain an anomaly?''}} 
& \multirow{2}{*}{\textbf{75.56}} & \multirow{2}{*}{\underline{6.68}} & \multirow{2}{*}{\textbf{80.15}} \\
\bottomrule
\end{tabular}
}
\vspace{1mm}
\caption{\fontsize{10}{12}\selectfont
Ablation study on text prompt templates under the label shift setting. The prompts are ordered by their relevance to anomaly detection, from task-irrelevant to anomaly-specific. Best result is \textbf{bolded} and second-best result is \underline{underlined}.}
\label{tab:prompt_ablation}
}
\end{table}

\subsection{Ablation Study on Text Prompt Templates}
We conduct an ablation study on the textual prompt used as input to the MLLM under the label shift setting. In Table~\ref{tab:prompt_ablation}, we evaluate four prompts that vary in their relevance to anomaly detection, ordered from task-irrelevant to anomaly-specific. Prompt (a) simply asks about an unrelated visual attribute of the scene, without referring to anomalies at all. Prompt (b) asks the MLLM to describe the video content in general, again without mentioning anomalies. Prompts (c) and (d) instead explicitly ask whether the video contains an anomaly, with (d) being the generic prompt adopted throughout CORE-VAD (Sec.3.1 of the main paper). As shown in Table~\ref{tab:prompt_ablation}, the task-irrelevant prompt (a) yields the lowest performance across all label shift settings, since it fails to leverage the contextual reasoning capability of the MLLM required for VAD. Using a general video understanding prompt (b) already leads to a considerable performance improvement. This indicates that even without explicit anomaly-related semantics, guiding the MLLM to reason about the video content helps produce more discriminative representations. When the prompt further contains anomaly-related semantics (c, d), CORE-VAD achieves the best performance across all label shift settings, with (c) and (d) showing comparable results despite their different wordings. These results suggest that CORE-VAD is insensitive to the exact prompt wording, as it leverages the MLLM's internal representations for discriminative anomaly detection rather than relying on prompt-dependent generative reasoning.

\section{Context-Aware MIL Loss}

\begin{table}[t]
\centering
\setlength{\tabcolsep}{1mm}
{
\small
\renewcommand{\arraystretch}{1.0}
\resizebox{0.43\textwidth}{!}{
\begin{tabular}{c l ccc}
\toprule
& \textbf{\makecell{Cumulative\\Deviation}}
& \textbf{\makecell{$\boldsymbol{N \rightarrow A}$\\AUC (\%)}}
& \textbf{\makecell{$\boldsymbol{A \rightarrow N}$\\FPR@0.5}}
& \textbf{\makecell{$\boldsymbol{N {+} A}$\\AUC (\%)}} \\
\midrule
(a) & w/o CA-MIL              & 73.01 & 8.33 & 73.94 \\
\midrule
(b) & Layers 1--6             & 73.13 & 8.19 & 74.02 \\
(c) & Layers 1--13            & 73.89 & 7.40 & 75.77 \\
\rowcolor{gray!25}
(d) & Layers 1--24            & 75.56 & 6.68 & 80.15 \\
\bottomrule
\end{tabular}
}
\vspace{0.5mm}
\caption{\fontsize{10}{12}\selectfont
Ablation study on the number of decoder layers used to compute Cumulative Deviation under label shifts on CueBench. ``w/o CA-MIL'' denotes CORE-VAD trained without the CA-MIL loss.}
\label{tab:cd_layer_ablation}
}
\end{table}

\subsection{Effect of Decoder-Layer Range for Cumulative Deviation}
We analyze how the number of decoder layers used to compute Cumulative Deviation (CD) affects the anomaly head in learning a context-dependent decision boundary under label shift. We compute CD using different numbers of decoder layers, from the early layers to the full decoder, and train CORE-VAD with the CA-MIL loss computed from each CD setting. As shown in Table~\ref{tab:cd_layer_ablation}, (b) (Layers 1--6) yields performance close to (a) (w/o CA-MIL). This indicates that the early layers may not yet encode sufficiently discriminative contextual information to identify context-dependent abnormal snippets. As the layer range extends to (c) (Layers 1--13), performance improves moderately across all label shift settings. Extending the range to (d) (Layers 1--24) leads to the largest improvement, achieving the best performance across all three settings. This trend is consistent with our verification of CD in the main paper (Sec.4.2, Fig.4), where the gap between normal and abnormal CD values progressively widens in deeper decoder layers. These results further support that CD captures context-dependent differences that become increasingly discriminative as they accumulate across decoder layers, providing a reliable signal for supervising context-dependent abnormal snippets.

\subsection{Ablation Study on the CA-MIL Loss Weight and the Number of Selected Snippets}
We conduct an ablation study on the two hyperparameters of the CA-MIL loss: the loss weight $\lambda$ and the number of selected snippets $k$. We evaluate three values of $\lambda \in \{0.1, 0.2, 0.5\}$ and four values of $k \in \{1, 2, 4, 8\}$ under the train-time label shift setting on CueBench~\cite{yu2026cuebench}. In Table~\ref{tab:lambda_k_sensitivity}, CORE-VAD achieves the best performance at $\lambda{=}0.2$ and $k{=}4$, which we adopt as the default setting. Across all settings, the performance varies only within a narrow range (78.85--80.15). This stability suggests that the context-dependent abnormal snippets identified by CD are consistently informative regardless of the exact selection size. It also indicates that the CD-based CA-MIL loss reliably provides useful supervision over a wide range of $\lambda$ and $k$, without requiring careful hyperparameter tuning.

\begin{table}[t]
\centering
\setlength{\tabcolsep}{1.5mm}
{
\small
\renewcommand{\arraystretch}{0.4}
\resizebox{0.3\textwidth}{!}{
\begin{tabular}{c c c c c}
\toprule
\multirow{2}{*}{\textbf{$\boldsymbol{\lambda}$}} &
\multicolumn{4}{c}{\textbf{$\boldsymbol{k}$}} \\
\cmidrule(lr){2-5}
& \textbf{1} & \textbf{2} & \textbf{4} & \textbf{8} \\
\midrule
0.1 & 79.11 & 79.60 & 80.02 & 79.31 \\
0.2 & 79.62 & 79.86 & \textbf{80.15} & 79.20 \\
0.5 & 79.08 & 79.50 & 79.92 & 78.85 \\
\bottomrule
\end{tabular}
}
\vspace{1mm}
\caption{\fontsize{10}{12}\selectfont
Ablation study on the CA-MIL loss weight $\lambda$ and the number of selected snippets $k$ under the train-time label shift setting on CueBench. We report frame-level AUC (\%).}
\label{tab:lambda_k_sensitivity}
}
\end{table}

\begin{table}[t]
\centering
\setlength{\tabcolsep}{1.0mm}
{
\small
\renewcommand{\arraystretch}{1.2}
\resizebox{0.48\textwidth}{!}{
\begin{tabular}{l c c c c c}
\toprule
\multirow{2}{*}{\textbf{Method}} & \multirow{2}{*}{\textbf{\makecell{MLLM / LLM}}} & \multirow{2}{*}{\textbf{\makecell{Latency\\(ms)}}} &
\textbf{UCF} &
\multicolumn{2}{c}{\textbf{XD}} \\
\cmidrule(lr){4-4}\cmidrule(lr){5-6}
& & & \textbf{AUC (\%)} & \textbf{AP (\%)} & \textbf{AUC (\%)} \\
\midrule
\multicolumn{6}{l}{\textit{Training-free VAD}} \\
\midrule
LAVAD~\citeyearpar{zanella2024harnessing} & \makecell{BLIP-2~\citeyearpar{li2023blip}\\LLaMA-2-13b-chat~\citeyearpar{touvron2023llama}} & 3791.0 & 80.28 & 60.02 & 82.89 \\
MoniTor~\citeyearpar{yang2025monitor} & \makecell{BLIP-2~\citeyearpar{li2023blip}\\GLM-4-Flash~\citeyearpar{hong2025glm}} & 5291.9 & 82.57 & 55.01 & 79.11 \\
\midrule
\multicolumn{6}{l}{\textit{Weakly Supervised VAD}} \\
\midrule
VERA~\citeyearpar{ye2025vera} & InternVL2-8B~\citeyearpar{chen2023internvl} & 3321.9 & 86.55 & 70.54 & 88.26  \\
CORE-VAD w/o CA-MIL & InternVL3-1B~\citeyearpar{zhu2025internvl3} & \textbf{119.5} & \underline{86.72} & \underline{78.91} & \textbf{93.95 }  \\
CORE-VAD & InternVL3-1B~\citeyearpar{zhu2025internvl3} & \textbf{119.5} & \textbf{87.03} & \textbf{79.33} & \underline{93.80}  \\
\bottomrule
\end{tabular}
}
\vspace{1mm}
\caption{\fontsize{10}{12}\selectfont
Comparison with MLLM-based VAD methods on UCF-Crime (UCF) and XD-Violence (XD). ``MLLM / LLM'' denotes the MLLM or LLM used by each method.}
\label{tab:mllm_comparison}
}
\end{table}

\subsection{CA-MIL Loss without Label Shift}
We examine how the CA-MIL loss affects performance in conventional VAD settings without label shift. In Table~\ref{tab:mllm_comparison}, we compare CORE-VAD with MLLM-based VAD methods on UCF-Crime (UCF)~\cite{Sultani_2018_CVPR} and XD-Violence (XD)~\cite{wu2020not}. All three methods leverage MLLMs in a generative manner to perform VAD: VERA~\cite{ye2025vera} is a weakly supervised method, while LAVAD~\cite{zanella2024harnessing} and MoniTor~\cite{yang2025monitor} are training-free methods. Although the comparison with the training-free methods is not strictly fair since they require no training, we include them to compare against the paradigm of using MLLMs generatively for VAD. As shown in Table~\ref{tab:mllm_comparison}, CORE-VAD outperforms all three methods with lower latency, as it adopts a much smaller MLLM backbone and derives snippet-level anomaly scores from a single forward pass. This suggests that leveraging the internal representations of a pre-trained MLLM can be an efficient way to exploit its contextual reasoning capability for VAD. We then compare CORE-VAD and CORE-VAD w/o CA-MIL to examine the behavior of the CA-MIL loss without label shift. The two variants achieve comparable performance on both benchmarks. Without label shift, the association between an event and its anomaly label remains consistent, allowing anomalous snippets to be selected by the score-based top-$k$ operation alone. This comparable performance indicates that CA-MIL remains compatible with standard MIL when conventional MIL supervision is already reliable. Together with the improvements observed under label shift in the main paper, these results suggest that CA-MIL provides complementary context-aware supervision while remaining compatible with conventional VAD settings.

\section{Token Pruning for VAD}
\label{sec:supple_C}

\begin{figure}[t]
    \centering
    \includegraphics[width=1.0 \linewidth]{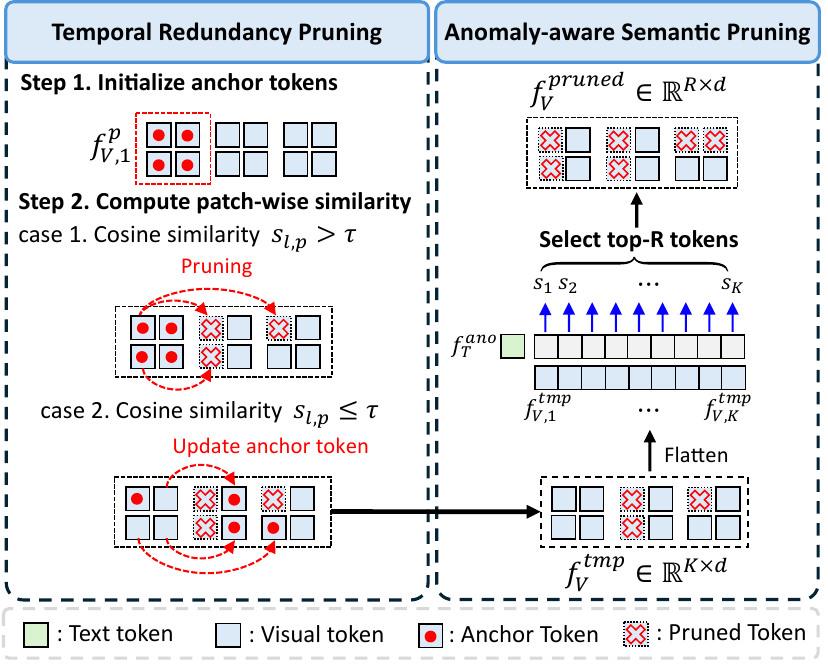}
    \caption{Illustration of the two-stage token pruning process in CORE-VAD.}
    \label{fig:framework_token_pruning} 
\end{figure}

\begin{algorithm2e}[t]
\footnotesize
\SetKwFor{ForEach}{for each}{do}{end}

\caption{Two-Stage Token Pruning for VAD}
\label{alg:token_pruning}
\DontPrintSemicolon
\KwIn{Visual tokens $f_V \in \mathbb{R}^{L \times P \times d}$, anomaly text token $f_T^{\text{ano}} \in \mathbb{R}^{d}$, threshold $\tau$, retained token number $R$}
\KwOut{Pruned visual tokens $f_V^{\text{pruned}} \in \mathbb{R}^{R \times d}$}
\textbf{Stage 1: Temporal Redundancy Pruning}\;
$f_V^{\text{tmp}} \leftarrow \varnothing$\;
\ForEach{patch index $p = 1,\dots,P$}{
    $f_{V,a}^{p} \leftarrow f_{V,1}^{p}$\;
    $f_V^{\text{tmp}} \leftarrow f_V^{\text{tmp}} \cup \{f_{V,a}^{p}\}$\;
    \For{$l = 2$ \KwTo $L$}{
        $s_{l,p} \leftarrow \langle f_{V,a}^{p}, f_{V,l}^{p}\rangle / (\|f_{V,a}^{p}\|\|f_{V,l}^{p}\|)$\;
        \If{$s_{l,p} \le \tau$}{
            $f_V^{\text{tmp}} \leftarrow f_V^{\text{tmp}} \cup \{f_{V,l}^{p}\}$\;
            $f_{V,a}^{p} \leftarrow f_{V,l}^{p}$\;
        }
    }
}
\textbf{Stage 2: Anomaly-Aware Semantic Pruning}\;
Let $f_V^{\text{tmp}} = \{f_{V,k}^{\text{tmp}}\}_{k=1}^{K}$\;
\For{$k = 1$ \KwTo $K$}{
    $s_{k} \leftarrow \langle f_{V,k}^{\text{tmp}}, f_T^{\text{ano}}\rangle / (\|f_{V,k}^{\text{tmp}}\|\|f_T^{\text{ano}}\|)$\;
}
$\mathcal{I}_R \leftarrow \mathrm{TopK}_R(\{s_k\}_{k=1}^{K})$\;
$f_V^{\text{pruned}} \leftarrow \{f_{V,k}^{\text{tmp}} \mid k \in \mathcal{I}_R\}$\;
\Return{$f_V^{\text{pruned}}$}
\end{algorithm2e}

\subsection{Details of Two-Stage Token Pruning}
\label{subsec:supple_token_pruning}
We provide the detailed illustration (Fig.~\ref{fig:framework_token_pruning}) and algorithm (Alg.~\ref{alg:token_pruning}) of the two-stage token pruning. 

\noindent\textbf{Temporal redundancy pruning.} This stage proceeds sequentially along the temporal axis for each spatial patch index $p$. The patch tokens of the first frame are initialized as the anchor tokens, and each subsequent frame is compared with the current anchor token at the same patch index using the cosine similarity in Eq.1 of the main paper. As illustrated in Fig.~\ref{fig:framework_token_pruning}, if the similarity exceeds the threshold $\tau$ (case 1), the compared token is regarded as encoding redundant information already contained in the anchor and is therefore discarded, while the anchor token remains unchanged for the comparison with the next frame. Otherwise (case 2), the compared token is considered to encode new information and becomes the new anchor token, while the previous anchor token is retained in the output set. Repeating this comparison from the first to the last frame removes tokens that are temporally redundant, leaving only the tokens that reflect meaningful temporal variations. Since the number of retained tokens $K$ depends on the temporal dynamics of each snippet, $K$ varies across snippets, and the retained tokens are flattened into a single sequence before anomaly-aware semantic pruning.

\noindent\textbf{Anomaly-aware semantic pruning.} Let the temporally retained visual tokens be $f_V^{\text{tmp}} = \{f_{V,k}^{\text{tmp}}\}_{k=1}^{K}$, and let $f_T^{\text{ano}} \in \mathbb{R}^{d}$ denote the embedding of the \textit{``anomaly''} text token. Each retained visual token is scored by its cosine similarity to $f_T^{\text{ano}}$, and the top-$R$ tokens with the highest similarity are retained as $f_V^{\text{pruned}} \in \mathbb{R}^{R \times d}$. Since $R$ is fixed regardless of the snippet-dependent $K$, this stage also standardizes the visual sequence length across snippets, allowing the language model to process a compact and fixed-size set of visual tokens. As both stages rely only on cosine similarities computed from the frozen vision encoder and text embeddings, the entire pruning process requires no additional trainable parameters.

\begin{table}[t]
\centering
\setlength{\tabcolsep}{1mm}
{
\small
\resizebox{0.48\textwidth}{!}{
\begin{tabular}{lcccccc}
\toprule
\textbf{\makecell{Retain \\ Ratio}} & \textbf{\makecell{Latency\\(ms)}} & \textbf{\makecell{FLOPs\\(G)}} & \textbf{\makecell{VRAM\\(GB)}} & \textbf{\makecell{$\boldsymbol{N \rightarrow A}$\\AUC (\%)}} & \textbf{\makecell{$\boldsymbol{A \rightarrow N}$\\FPR@0.5}} & \textbf{\makecell{$\boldsymbol{N {+} A}$\\AUC (\%)}} \\
\midrule
100\%  & 230.1 & 2007.5 & 6.23 & 77.02 & 5.88 & 81.21 \\
50\%   & 156.4 & 1161.2 & 5.88 & 75.83 & 6.39 & 80.45 \\
\rowcolor{gray!25}
25\%   & 119.5 & 784.1  & 5.70 & 75.56 & 6.68 & 80.15 \\
12.5\% & 101.1 & 598.2  & 5.61 & 70.79 & 10.93 & 75.82 \\
6.25\% & 91.9  & 505.7  & 5.57 & 64.10 & 16.43 & 71.33 \\
\bottomrule
\end{tabular}
}
\vspace{1mm}
\caption{\fontsize{10}{12}\selectfont
Effect of the token retain ratio on efficiency and performance under label shifts on CueBench.}
\label{tab:token_retain_ratio}
}
\end{table}

\subsection{Effect of Retain Ratio}
We analyze the effect of different visual token retain ratios on the efficiency and label-shift performance of CORE-VAD. As shown in Table~\ref{tab:token_retain_ratio}, processing all visual tokens requires 2007.5G FLOPs, 230.1 ms latency, and 6.23 GB VRAM. Retaining only 25\% of the visual tokens reduces these costs to 784.1G FLOPs, 119.5 ms, and 5.70 GB, corresponding to reductions of 60.9\% in FLOPs, 48.1\% in latency, and 8.5\% in VRAM usage. Across the label-shift settings, retaining 25\% of the visual tokens preserves 98.4\% of the average AUC compared with using all tokens, while increasing FPR@0.5 by only 0.80 points. Even with a more aggressive retain ratio of 12.5\%, the computational cost further decreases to 598.2G FLOPs, 101.1 ms, and 5.61 GB VRAM while retaining 92.7\% of the average AUC, although FPR@0.5 increases by 5.05 points. These results demonstrate that our token pruning effectively preserves anomaly-relevant visual tokens while significantly reducing computational cost.

\begin{table}[t]
\centering
\setlength{\tabcolsep}{1.5mm}
{
\small
\renewcommand{\arraystretch}{1.25}
\resizebox{0.48\textwidth}{!}{
\begin{tabular}{l c c c c c c}
\toprule
\textbf{Method} &
\textbf{\makecell{Latency\\(ms)}} &
\textbf{\makecell{FLOPs\\(G)}} &
\textbf{\makecell{VRAM\\(GB)}} &
\textbf{\makecell{$\boldsymbol{N \rightarrow A}$\\AUC (\%)}} &
\textbf{\makecell{$\boldsymbol{A \rightarrow N}$\\FPR@0.5}} &
\textbf{\makecell{$\boldsymbol{N {+} A}$\\AUC (\%)}} \\
\midrule
CORE-VAD $^{\dagger}$         & 230.1 & 2007.5 & 6.23 & 77.02 & 5.88 & 81.21 \\
\midrule
\hspace{2pt} w/ EViT          & 123.2 & 812.3 & \underline{5.71} & 69.19 & 10.25 & 74.96 \\
\hspace{2pt} w/ ToMe          & \underline{121.9} & \underline{803.0} & 5.73 & 70.88 & 9.74 & 75.08 \\
\hspace{2pt} w/ FastV         & 134.2 & 886.7 & 6.02 & \underline{72.91} & \underline{7.70} & \underline{78.91} \\
\hspace{2pt} \textbf{w/ Ours} & \textbf{119.5} & \textbf{784.1} & \textbf{5.70} & \textbf{75.56} & \textbf{6.68} & \textbf{80.15} \\
\bottomrule
\end{tabular}
}
\vspace{1mm}
\caption{\fontsize{10}{12}\selectfont
Comparison with token pruning methods. $^{\dagger}$ denotes a CORE-VAD without token pruning.}
\label{tab:pruning_comparison}
}
\end{table}

\subsection{Comparison with Token Pruning Methods}
We compare our two-stage token pruning with existing token pruning methods under the label shift setting on CueBench~\cite{yu2026cuebench}. EViT~\cite{liang2022not} and ToMe~\cite{bolya2022token} rely on visual cues alone, such as class-token attention or inter-visual-token similarity, without any anomaly-related guidance. As a result, they may discard tokens that are less salient in a general sense but still relevant to anomalies. FastV~\cite{chen2024image} instead prunes tokens based on the attention weights of the language model. This requires access to explicit attention maps, introducing additional computational overhead within the language model itself. As shown in Table~\ref{tab:pruning_comparison}, our token pruning achieves lower latency and FLOPs than all three methods while also achieving the best performance across all label shift settings. These results suggest that our pruning strategy designed for VAD can effectively retain temporally informative and anomaly-relevant tokens, offering a simple yet effective solution for reducing the computational cost of MLLM-based VAD.

\begin{table}[t]
\centering
\setlength{\tabcolsep}{1.0mm}
{
\small
\renewcommand{\arraystretch}{1.2} 
\resizebox{0.48\textwidth}{!}{
\begin{tabular}{cccccc}
\toprule
\textbf{\makecell{Threshold\\$\boldsymbol{\tau}$}} &
\textbf{\makecell{Latency\\(ms)}} &
\textbf{\makecell{FLOPs\\(G)}} & 
\textbf{\makecell{$\boldsymbol{N \rightarrow A}$\\AUC (\%)}} & \textbf{\makecell{$\boldsymbol{A \rightarrow N}$\\FPR@0.5}} & \textbf{\makecell{$\boldsymbol{N {+} A}$\\AUC (\%)}} \\
\midrule
0.90 & 126.8 & 924.0 & 74.88 & 7.36 & 79.69 \\
0.95 & 131.1 & 963.9 & 75.29 & 6.87 & 80.01 \\
\rowcolor{black!10}
0.99 & 135.2 & 981.7 & 75.56 & 6.68 & 80.15 \\
\bottomrule
\end{tabular}
}
\vspace{1mm}
\caption{\fontsize{10}{12}\selectfont
Performance comparison under different temporal redundancy pruning thresholds $\tau$.}
\label{tab:tp_threshold_ablation}
}
\end{table}

\subsection{Ablation Study on Temporal Redundancy Threshold $\tau$}
We analyze the effect of the temporal redundancy threshold $\tau$ in Table~\ref{tab:tp_threshold_ablation}, where we evaluate three values ($\tau \in \{0.90, 0.95, 0.99\}$) under label shift setting on CueBench~\cite{yu2026cuebench}. A higher $\tau$ retains more tokens by applying a stricter criterion for redundancy, whereas a lower $\tau$ aggressively prunes tokens by treating more patches as temporally redundant. In Table~\ref{tab:tp_threshold_ablation}, increasing $\tau$ from 0.90 to 0.99 consistently improves detection performance across all label shift settings, suggesting that a higher threshold better preserves temporally informative tokens that are relevant to anomaly detection, at the cost of a marginal increase in latency and FLOPs. However, the performance differences across thresholds are relatively small, indicating that CORE-VAD is not highly sensitive to the choice of $\tau$. While lower values of $\tau$ marginally reduce computational cost, setting $\tau = 0.99$ achieves the best performance with only a modest increase in latency and FLOPs, and is therefore adopted as the default.

\begin{figure}[t]
    \centering
    \includegraphics[width=0.9\linewidth]{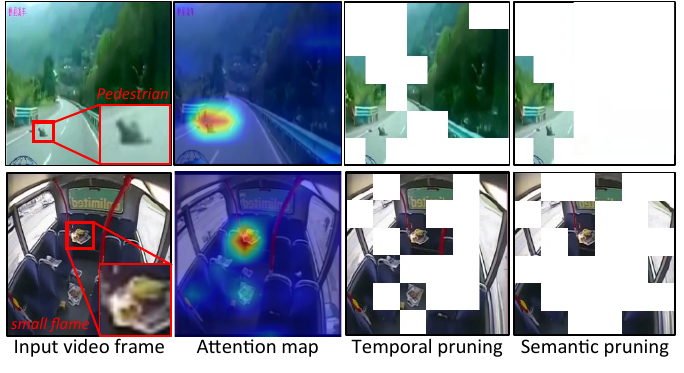}
    \caption{Visualization of token pruning stages on small-scale anomaly samples from the UCF-Crime (\textit{Arson}) and TAD (\textit{Pedestrian on road}) datasets.}
    \label{fig:supple_small_scale} 
\end{figure}

\begin{table}[t]
\centering
\setlength{\tabcolsep}{1.0mm}
{
\small
\renewcommand{\arraystretch}{0.7}
\resizebox{0.42\textwidth}{!}{
\begin{tabular}{l c c c c}
\toprule
\multirow{2}{*}[-0.7ex]{\textbf{Method}} &
\multicolumn{2}{c}{\textbf{UCF - Arson}} &
\multicolumn{2}{c}{\textbf{TAD - Pedestrian}} \\
\cmidrule(lr){2-3}\cmidrule(lr){4-5}
& \textbf{Large} & \textbf{Small} & \textbf{Large} & \textbf{Small} \\
\midrule
VadCLIP~\citeyearpar{wu2024vadclip}                           & 72.10 & 69.77 & 70.41 & 69.13 \\
DSANet~\citeyearpar{yin2026learning}                          & 74.21 & 71.46 & 71.74 & 69.92 \\
\midrule
\textbf{CORE-VAD$^{\dagger}$}   & \textbf{78.23} & \textbf{76.03} & \textbf{77.56} & \textbf{74.78} \\
\textbf{CORE-VAD}               & \underline{77.49} & \underline{75.10} & \underline{76.49} & \underline{74.10} \\
\bottomrule
\end{tabular}
}
\vspace{1mm}
\caption{\fontsize{10}{12}\selectfont
Performance comparison on large- and small-scale anomalies. We report frame-level AUC (\%) for \textit{Arson} on UCF-Crime (UCF) and \textit{Pedestrian on Road (Pedestrian)} on TAD. Best result is \textbf{bolded} and second-best result is \underline{underlined}. $^{\dagger}$ denotes a CORE-VAD without token pruning.}
\label{tab:small_anomaly}
}
\end{table}

\subsection{Robustness Across Anomaly Scales}
We evaluate whether our token pruning method affects VAD performance on small-scale anomaly events, as pruning could inadvertently remove tokens corresponding to such subtle anomaly cues. To this end, we manually construct a small-scale anomaly benchmark by splitting videos based on the spatial size of anomalous regions, where anomalies covering at most two patch tokens are considered small-scale and the rest large-scale. We select representative anomaly categories with characteristically small-scale anomaly patterns: \textit{Pedestrian on Road} from TAD~\cite{lv2021localizing} and \textit{Arson} from UCF-Crime~\cite{Sultani_2018_CVPR}. We first qualitatively examine the behavior of our token pruning module on small-scale anomaly samples in Fig.~\ref{fig:supple_small_scale}. For the \textit{Pedestrian on Road} sample (top row), the pruning stages retain the tokens corresponding to the small pedestrian region on the road. Similarly, for the \textit{Arson} sample (bottom row), the retained tokens concentrate on the small flame despite the dominance of irrelevant content. These results suggest that our two-stage token pruning maintains sensitivity to small-scale anomalies across different scene types. To quantitatively validate this, we report results in Table~\ref{tab:small_anomaly}. Compared with CORE-VAD without token pruning (CORE-VAD$^{\dagger}$), token pruning leads to a marginal performance drop across both large- and small-scale anomalies, with no notable disparity between the two scales. Moreover, CORE-VAD consistently outperforms MIL-based WSVAD methods (DSANet~\cite{yin2026learning} and VadCLIP~\cite{wu2024vadclip}) on both large- and small-scale anomalies. These results suggest that our proposed token pruning remains reasonably robust to small-scale anomaly events, regardless of the anomaly scale.

\begin{table}[t]
\centering
\setlength{\tabcolsep}{1.0mm}
{
\small
\renewcommand{\arraystretch}{1.3} 
\resizebox{0.48\textwidth}{!}{
\begin{tabular}{l c c c c c c c c c c}
\toprule
\multirow{2}{*}{\textbf{Setting}} &
\multicolumn{5}{c}{\textbf{FLOPs (G)}} &
\multicolumn{5}{c}{\textbf{Latency (ms)}} \\
\cmidrule(lr){2-6}\cmidrule(lr){7-11}
& \textbf{VE} & \textbf{TP} & \textbf{SP} & \textbf{LM} & \textbf{Total}
& \textbf{VE} & \textbf{TP} & \textbf{SP} & \textbf{LM} & \textbf{Total} \\
\midrule
\textbf{Baseline (B)} & 360.7 & -- & -- & 1646.8 & 2007.5
                      & 42.7  & -- & -- & 187.4  & 230.1 \\
\textbf{B+TP}         & 360.7 & 0.002 & -- & 981.7 & 1342.4
                      & 42.7  & 2.1   & -- & 135.2  & 180.0 \\
\rowcolor{black!10}
\textbf{B+TP+SP}      & 360.7 & 0.002 & 0.03 & 423.4 & 784.1
                      & 42.7  & 2.1   & 0.6  & 74.1   & 119.5 \\
\bottomrule
\end{tabular}
}
\vspace{1mm}
\caption{\fontsize{10}{12}\selectfont
Stage-wise FLOPs and latency breakdown, where VE denotes the visual encoder with a projection layer, TP and SP denote the Temporal Redundancy Pruning module and the Anomaly-aware Semantic Pruning module, and LM denotes the language model with the score head.}
\label{tab:computational_breakdown}
}
\end{table}

\subsection{Computational Breakdown}
We present a stage-wise breakdown of FLOPs and latency for each component of our token pruning module in Table~\ref{tab:computational_breakdown}. The baseline (B) consists of the visual encoder with projection layer (VE) and the language model with score head (LM), with no token pruning applied. Adding temporal redundancy pruning (B+TP) reduces the FLOPs of the language model from 1646.8G to 981.7G by discarding temporally redundant visual tokens before the language model, while introducing only negligible overhead (0.002G FLOPs, 2.1ms latency) in the pruning module itself. Further adding anomaly-aware semantic pruning (B+TP+SP) additionally reduces the language model FLOPs to 423.4G with a marginal cost of 0.03G FLOPs and 0.6ms latency. Overall, the full token pruning pipeline (B+TP+SP) achieves a total of 784.1G FLOPs and 119.5ms latency, corresponding to a 61.0\% reduction in total FLOPs compared to the baseline, while the pruning modules themselves account for only a negligible fraction of the total computational cost. These results demonstrate that our two-stage token pruning effectively reduces the computational burden of the language model with minimal overhead.

\subsection{Visualization of token pruning}
\label{sec:supple_pruning_vis}
\begin{figure*}[t]
\centering
\includegraphics[width=0.7\linewidth]{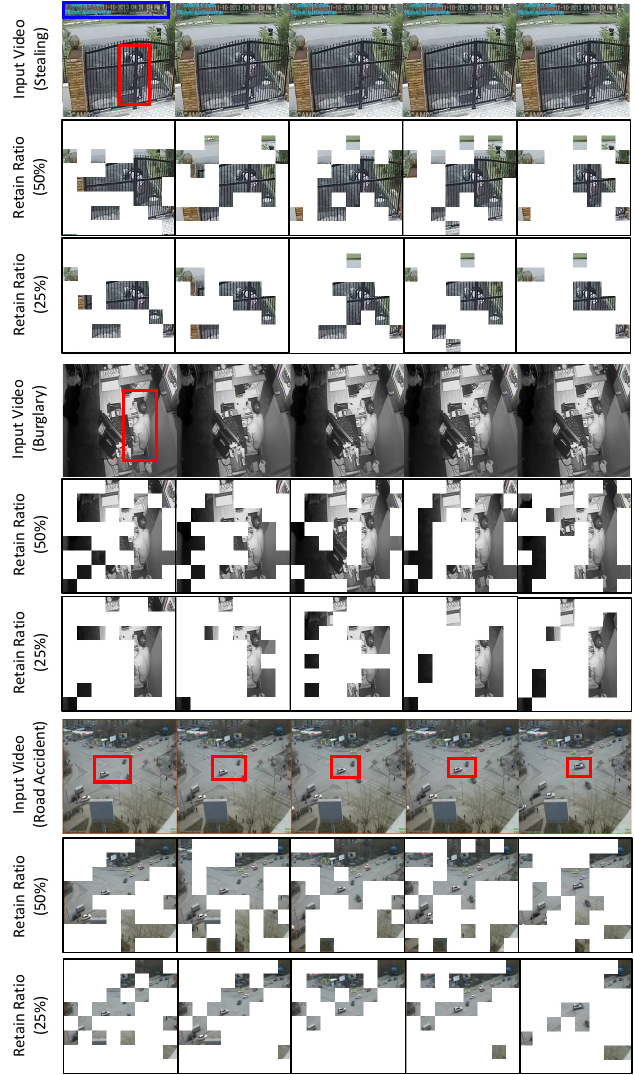}
\caption{Visualization of visual tokens pruned by the proposed token pruning module. The top row shows the input video frames with the anomalous regions highlighted in red. The middle and bottom rows depict the retaining visual tokens when retaining 50\% and 25\% of tokens, respectively, where pruned tokens are masked in white.}
\label{fig:supple_pruning_qualitative_results}
\end{figure*}

We visualize token pruning at different retain ratios in Fig.~\ref{fig:supple_pruning_qualitative_results}. For each video, the first row shows the original input frames without pruning. The second row shows the remaining visual tokens when 50\% of the tokens are retained, and the third row shows the case where 25\% of the tokens are retained. Both the second and third rows are obtained after applying the full two-stage pruning procedure: we first apply temporal redundancy token pruning with a threshold of $\tau = 0.99$, and then perform anomaly-aware semantic pruning in the second stage. In the \textit{"Stealing"} example, tokens retained at both 50\% and 25\% ratios concentrate on the person opening the gate, while tokens on the overlaid timestamp at the top of the frame (highlighted with a blue box in the first row) are removed. This indicates that the pruning module discards non-informative regions such as text overlays, and keeps tokens on anomaly-related regions. In the \textit{"Burglary"} example, the retained tokens are centered on the person behind the counter and nearby objects, even though the scene is an indoor, low-light environment that differs from the outdoor CCTV in the \textit{"Stealing"} example. This indicates that the token pruning module still selects anomaly-relevant regions under a change of domain and illumination. In the \textit{"Road Accident"} example, the retained tokens align with the small vehicles involved in the collision, whereas wide regions of road and buildings are pruned away, including when only 25\% of tokens are kept, demonstrating that the module can focus on small anomaly instances. Across these three videos, the visualized masks support that the pruning procedure consistently preserves tokens on anomaly-related areas under diverse scenes and anomaly types.

\section{Limitations and Future Work}
In this work, we identify context-dependent label shift in weakly supervised video anomaly detection and propose CORE-VAD, which reinterprets a pre-trained MLLM as a discriminative VAD encoder and supervises context-dependent abnormal snippets through the CA-MIL loss. Instead of designing a more complex anomaly head, this paper focuses on how contextual information encoded in a pre-trained MLLM can be leveraged for anomaly detection under label shift. Accordingly, CORE-VAD freezes the MLLM encoder and trains only a lightweight anomaly head. However, its ability to distinguish context-dependent anomalies is inherently bounded by the contextual information already encoded in the pre-trained MLLM. If a target domain involves highly specialized or rare contexts that were not sufficiently covered by the MLLM during pretraining, the frozen representations may fail to capture the relevant contextual cues. 
A practical constraint also arises in evaluating VAD under label shift. A rigorous evaluation of label shift requires paired normal- and abnormal-context instances of the same event, together with precise temporal annotations of each context. CueBench~\cite{yu2026cuebench} currently satisfies this requirement, and our label shift evaluation is therefore built around it. We additionally evaluate label shift on four public VAD benchmarks (UCF-Crime~\cite{Sultani_2018_CVPR}, XD-Violence~\cite{wu2020not}, LAD~\cite{wan2021anomaly}, and TAD~\cite{lv2021localizing}) by leveraging their events that correspond to the conditional anomaly events of CueBench. However, the range of events that can be examined remains limited to those defined in CueBench. To address these limitations, we consider two directions for future work. First, exploring architectural designs or lightweight adaptation strategies for the frozen MLLM encoder could help the model capture contextual cues beyond what is already encoded during pretraining. This may improve robustness particularly for domains with specialized or rare contexts, without sacrificing the efficiency benefits of the single-forward encoding. Second, extending label shift evaluation by collecting data with a broader range of context-dependent events beyond those in CueBench would enable a more comprehensive assessment of context-aware VAD in real-world scenarios.

\end{document}